\documentclass[10pt,twocolumn,letterpaper]{article}
\usepackage[pagenumbers]{cvpr}

\usepackage{microtype}

\usepackage[T1]{fontenc}

\newcommand{\R}{\mathbb{R}}

\usepackage{marvosym}
\usepackage{multirow}
\definecolor{cvprblue}{rgb}{0.21,0.49,0.74}
\usepackage[pagebackref,breaklinks,colorlinks,allcolors=cvprblue]{hyperref}
\def\confName{CVPR}
\def\confYear{2027}
\newif\ifrealrobot
\realrobotfalse
\title{HeyCine: Language-Directed Embodied Cinematography via Progress-Grounded Relational Control}
\author{
Kui Wu$^{1,*}$,\quad Beiyu Guo$^{2,*}$,\quad Peijin Lin$^{2}$,\quad Fuyuan Yang$^{3}$,\quad Haijun Liu$^{4}$,\\[2pt]
Siwen Wang$^{5}$,\quad Zhoujun Li$^{1}$,\quad Hao Chen$^{2,\text{\Letter}}$,\quad Fangwei Zhong$^{3,\text{\Letter}}$\\[5pt]
{\normalsize $^{1}$Beihang University \quad $^{2}$City University of Macau \quad $^{3}$Beijing Normal University}\\[1pt]
{\normalsize $^{4}$Minzu University of China \quad $^{5}$Mohamed bin Zayed University of Artificial Intelligence}\\[3pt]
{\small $^{*}$Equal contribution \quad $^{\text{\Letter}}$Corresponding authors}\\[3pt]
{\small \textbf{Project Page:} \url{https://heycine.github.io/}}
}

\makeatletter
\apptocmd{\@maketitle}{%
  \noindent\begin{minipage}{\textwidth}
    \centering
    \captionsetup{type=figure}
    \includegraphics[width=\textwidth]{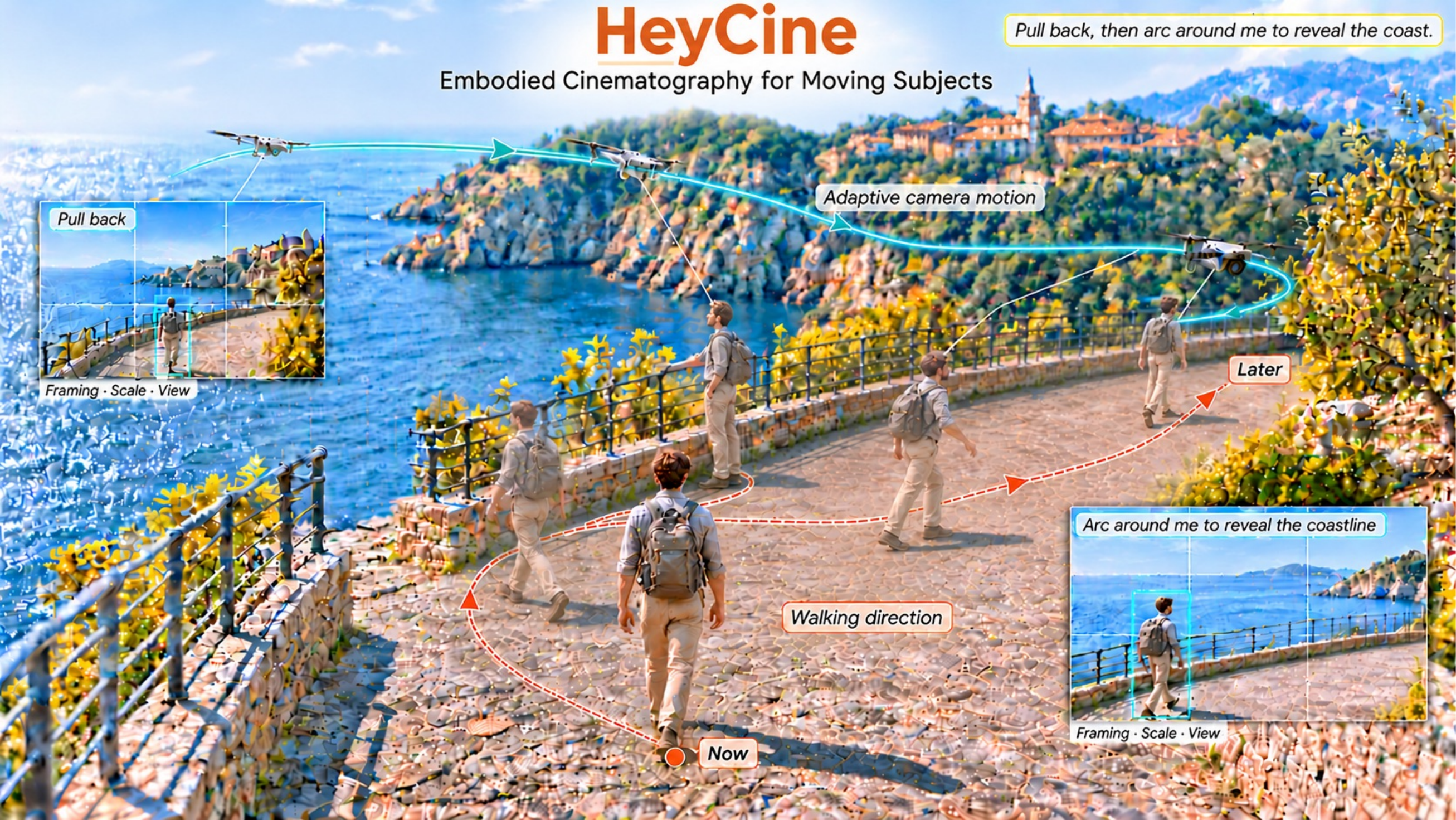}
    \caption{\textbf{Language-directed embodied cinematography of a moving subject.} Imagine simply telling your drone, \emph{``Pull back, then arc around me to reveal the coast''}: \textbf{HeyCine} continuously reshapes its 3D flight path as the hiker walks along an unpredicted coastal trail, coordinating image framing, subject scale, and azimuthal viewpoint online.}
    \vspace{5mm}
    \label{fig:teaser}
  \end{minipage}\par
  \smallskip
}{}{\PackageError{heycine}{Could not insert the title-page teaser}{}}
\makeatother

\begin{document}
\maketitle
\begin{abstract}
We study language-directed embodied cinematography, where a physical camera
autonomously films a moving subject from a plain-language shot.
Such a shot demands steady progress and real-time reaction to unpredicted
subject motion and platform lag, yet open-loop planners lose the subject and
numeric-goal controllers stall when intent changes mid-shot. We introduce
\textbf{HeyCine}, a \textbf{progress-grounded relational control} framework that
keeps shot progress and real-time correction separate. Its vision-language
planner reads the language shot, past frames, and a coarse progress estimate,
predicting short-horizon camera--subject relation changes without relying on
elapsed time. Grounding turns these changes into concrete targets, re-anchoring
them to live views and locking distance and height when instructed. Those
targets drive a residual flight policy trained to recover from abrupt switches
and a fast gaze loop; together they keep the subject in frame. The framework is
trained on \textbf{CineKite-1M}, a 28-hour synthetic flight dataset
($810\mathrm{K}{+}$ verified clips) from our automated closed-loop pipeline, and
evaluated on our \textbf{CineKite} benchmark across 35 shot categories. Across
14 unseen high-fidelity scenes, HeyCine reaches $97.2\%$ direction consistency
on single-shot episodes, with $11\text{--}21\times$ lower jerk than privileged
numeric-goal controllers. Under mid-shot switches, it also outperforms
numeric-goal MPC on all six metrics.
\end{abstract}

\section{Introduction}
\label{sec:intro}

Embodied cinematography aims to execute expressive camera movements from natural
language, with a physical camera autonomously filming a moving subject. This exposes a tension between \emph{shot progress} and
\emph{real-time correction}. The camera must advance the requested visual
transition while compensating online for unpredicted subject motion and platform
lag. In \cref{fig:teaser}, widening a rule-of-thirds shot before switching into an azimuthal arc requires reshaping the 3D path online. As the subject turns or
changes pace, the drone has to redirect momentum without losing composition or
altitude. We study this setting with a gimbaled aerial camera filming unscripted walkers.

Existing approaches address only parts of this problem. Virtual cinematography
methods such as CCD~\cite{jiang2024ccd}, E.T.~\cite{courant2024et}, and
Auteur~\cite{kizil2026auteur} synthesize expressive motions for massless virtual
cameras under scripted dynamics, bypassing platform inertia and sensing delays.
Language-to-trajectory aerial planners like ACDC~\cite{lin2025acdc} and
DiffusionCinema~\cite{serpiva2026diffusioncinema} generate flyable drone paths,
yet typically operate open-loop or assume stationary or predetermined targets;
when the subject accelerates or turns unexpectedly, precomputed trajectories lose
the subject. Conversely, optimization and feedback controllers such as
CineMPC~\cite{pueyo2024cinempc} and classical visual servoing~\cite{espiau1992visual} track moving subjects against geometric targets.
Yet they rely on hand-tuned numeric goals and lack a visual-progress mechanism, leaving multi-stage language intent and mid-shot instruction changes out of reach.

Our key insight is that shot intent remains invariant in \emph{camera--subject relations} even when the 3D path changes drastically. A relational command specifies which factors evolve and which stay locked, such as orbiting at fixed distance or rising while holding framing. This holds even as the subject pauses, accelerates, or turns. Realizing this separation in closed loop, however, introduces three coupled challenges. First, elapsed time is an unreliable proxy for shot progress under platform lag. Second, raw relational predictions induce cross-axis drift, such as radial expansion or vertical climb during orbits. Third, online switches leave the drone in off-nominal velocity and distance states where nominal controllers stall.

To address these challenges, we introduce \textbf{HeyCine}, a \textbf{Progress-Grounded Relational Control} framework that decouples shot progression from disturbance rejection in camera--subject relation space. Instead of predicting world waypoints or requiring numeric goals, HeyCine conditions a vision-language relation planner on observed visual progress since stage onset. An invariant-preserving grounding stage then re-anchors these plans to live observations and locks radius and height, yielding targets for decoupled airframe-reflex and optical-gaze loops. We train at scale on \textbf{CineKite-1M}, a dataset curated by an automated closed-loop pipeline.

To evaluate closed-loop filming under unpredicted motion without a fixed 3D reference path, we introduce \textbf{CineKite}, a 35-category benchmark grounded in cinematographic principles~\cite{mascelli1965five,brown2016cinematography} across composition, distance, height, and orbit. On \textbf{CineKite-Single}, HeyCine improves direction consistency by $+39.3\,\mathrm{pp}$ over the best language baseline (matching privileged numeric-goal MPC), leads all language baselines on invariant preservation, and cuts jerk by $11\text{--}21\times$ over privileged numeric-goal controllers. Under online switches in \textbf{CineKite-Switch}\ifrealrobot, complemented by physical flight demonstrations\fi, it outperforms numeric-goal MPC across all six metrics. Privileged numeric-goal PID stays competitive only with externally smoothed stage references; under unsmoothed step switches it loses the subject in $32\%$ of cases (\cref{tab:interface_reanchor}).

Our main contributions are as follows:
\begin{enumerate}[leftmargin=*,itemsep=1pt,topsep=1pt]
  \item \textbf{Progress-grounded relational control.} We cast language-directed filming as closed-loop control in camera--subject relation space, decoupling shot progression from high-frequency disturbance compensation.
  \item \textbf{Physically consistent execution with unreset switches.} An execution mechanism maps predicted relation changes to physically consistent references via onset re-anchoring and geometric radius/height locks, with a recovery-trained reflex that absorbs online instruction switches without state resets.
  \item \textbf{CineKite-1M and CineKite.} A dataset and benchmark centered on dynamic subjects and continuous instruction switches: $28$ flight hours with $810\mathrm{K}{+}$ verified clips, and a 35-category closed-loop testbed with unified metrics.
\end{enumerate}

\begin{figure*}[t]
  \centering
  \includegraphics[width=\textwidth]{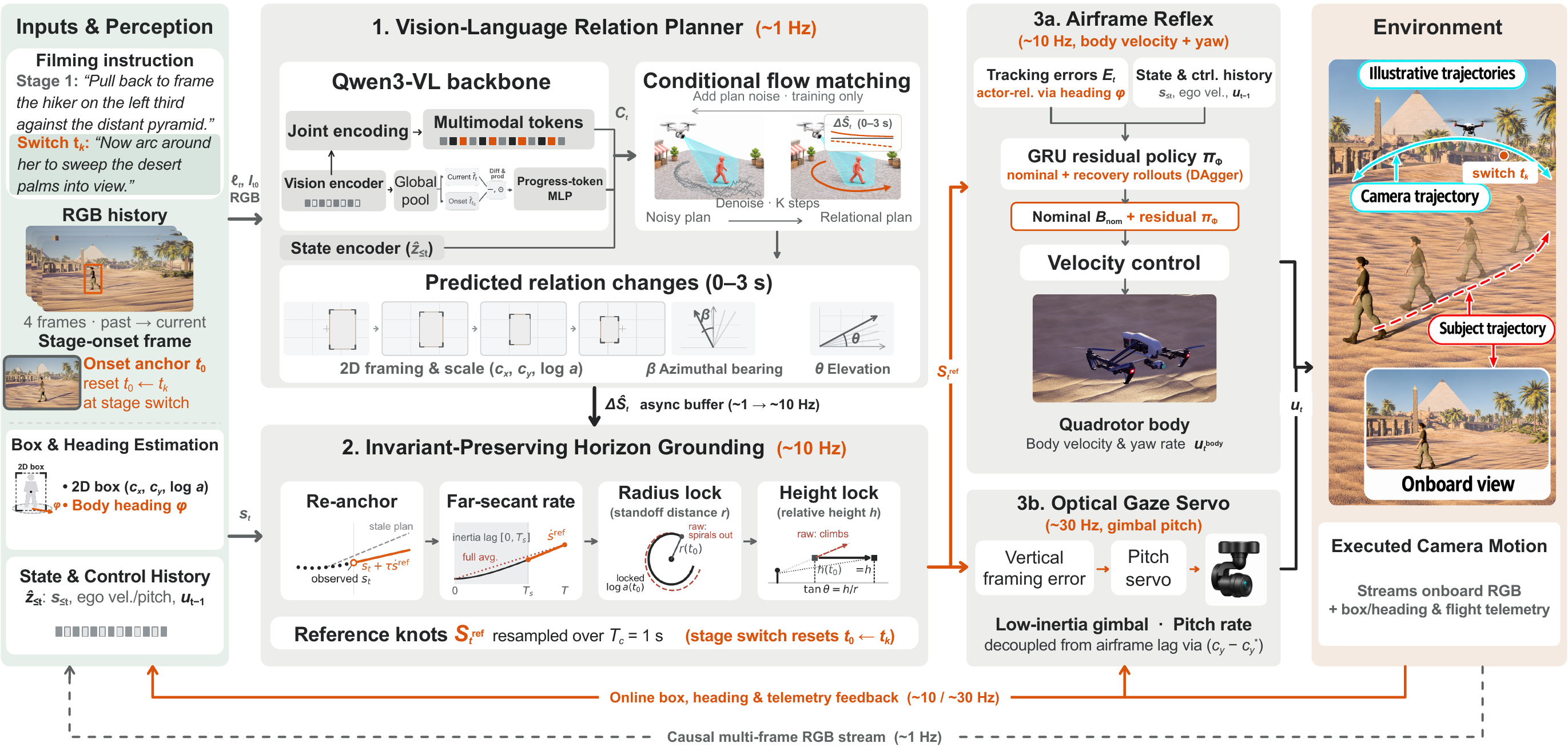}
  \caption{\textbf{Overview of HeyCine.} The system takes language instructions (with online switches), 4-frame RGB history, an onset frame, and 2D box/heading cues without 3D meshes or depth. \textbf{(1) Vision-Language Relation Planner} (${\sim}1\,\mathrm{Hz}$) fuses Qwen3-VL features with an onset-anchored visual progress token via conditional flow matching to predict $3\,\mathrm{s}$ relational plans. Across an asynchronous buffer, \textbf{(2) Invariant-Preserving Horizon Grounding} (${\sim}10\,\mathrm{Hz}$) re-anchors plans to live observations, extracts far-secant rates, and enforces radius and height locks. \textbf{(3a) Airframe Reflex} (${\sim}10\,\mathrm{Hz}$) applies a GRU residual policy trained on nominal and recovery rollouts, decoupled from \textbf{(3b) Optical Gaze Servo} (${\sim}30\,\mathrm{Hz}$) pitch control.}
  \label{fig:architecture}
\end{figure*}

\vspace{-0.1cm}
\section{Related Work}
\vspace{-0.1cm}
\label{sec:related}

\paragraph{Language-Driven and Virtual Cinematography.}
Virtual cinematography models generate expressive camera trajectories from semantic cues, yet lack physical closed-loop feedback. Prior methods synthesize paths from text, character motion, or framing cues~\cite{jiang2024ccd,courant2024et,courant2025pulpmotion,he2024cameractrl}, learn actor-relative framing programs~\cite{kizil2026auteur} or egocentric intent~\cite{sun2026lime}, and use agentic visual critique~\cite{zhang2026filmflow}. However, these methods assume massless virtual cameras or scripted motion. HeyCine instead grounds language plans in causal visual progress and corrective physical execution.

\paragraph{Embodied Filming and Feedback Control.}
Autonomous aerial filming integrates subject tracking, artistic objectives, and trajectory optimization~\cite{bonatti2018,bonatti2020,espiau1992visual}. CineMPC~\cite{pueyo2024cinempc} jointly optimizes camera extrinsics and intrinsics for dynamic targets, whereas ACDC~\cite{lin2025acdc}, DiffusionCinema~\cite{serpiva2026diffusioncinema}, and CineCraft~\cite{tran2026cinecraft} translate language or shot plans into trajectories and mobile capture guidance. However, optimization trackers require expert-specified numerical targets and 3D pose, while language planners remain largely open-loop; HeyCine infers relational progression directly from text and 2D cues to drive closed-loop flight across switches.

\paragraph{Hierarchical Planning and Reactive Control.}
Recent embodied architectures decouple slow VLM reasoning from fast visuomotor policies~\cite{li2025hamster,shi2025hirobot,chen2025fastinslow,chen2026lima} or adapt visual tracking via language~\cite{wu2026hievt}, building on interactive imitation~\cite{ross2011dagger} to cover off-nominal states. HeyCine specializes this hierarchy to evolving 3D camera--subject relations, bridging ${\sim}1\,\mathrm{Hz}$ relation planning and high-rate flight via invariant-preserving grounding and transition-recovery control.

\section{Problem Formulation}
\label{sec:problem}

\paragraph{Causal Embodied Filming.}
At time $t$, an active natural-language instruction $\ell_t$ directs a gimbaled aerial camera filming a human with unobserved future motion. Given $\ell_t$ and causal stream $h_t = \{\mathcal{I}_{\leq t}, \hat{z}_{\leq t}\}$---comprising 4-frame RGB history $\mathcal{I}_{\leq t} = \{I_{t_i}\}_{t_i\leq t}$ ($0.5\,\mathrm{s}$ step) and lightweight states $\hat{z}_{\leq t}$ (2D box and coarse body heading $\varphi$ from a shared perception frontend~\cite{shin2024wham} without 3D depth or meshes, plus ego velocity/yaw-rate, gimbal pitch, and $u_{t-1}$)---a closed-loop policy outputs body-frame velocity and yaw-rate commands $u_t^{\mathrm{body}}=[v_x,v_y,v_z,\dot{\psi}]^\top$ together with gimbal pitch rate $\dot{\theta}_g$ under unmodeled flight dynamics and subject motion.

\paragraph{Visual Relations and Instruction Semantics.}
To decouple shot progression from world coordinates, we represent camera--subject geometry via five visual channels:
\begin{equation}
  s_t=[c_x(t),c_y(t),\log a(t),\beta(t),\theta(t)]^\top,
  \label{eq:relation}
\end{equation}
where $(c_x,c_y)$ is the normalized 2D box center, $a$ is normalized box area encoding apparent scale, $\beta$ is horizontal camera--subject bearing (anchored to the onset optical sightline so azimuthal orbit sweep $\Delta\beta$ evolves independently of 2D framing $c_x$; Supplementary Material), and $\theta$ is calibrated elevation angle. These channels are image-space observations of four physical factors: composition maps to $(c_x,c_y)$, orbit to $\beta$, while standoff radius $r$ and relative height $h$ are jointly encoded by $(\log a,\theta)$ via $\tan\theta = h/r$ and $a \propto (r^2+h^2)^{-1}$. Instruction $\ell_t$ specifies transitions on these factors, partitioning them into \textbf{active axes} $\mathcal{A}(\ell_t)$ that must evolve and \textbf{invariant axes} $\mathcal{I}(\ell_t)$ that must remain locked against subject motion and lag; \cref{sec:interface} enforces these factor-level invariants on the channel references.

\begin{figure}[t]
  \centering
  \includegraphics[width=\columnwidth]{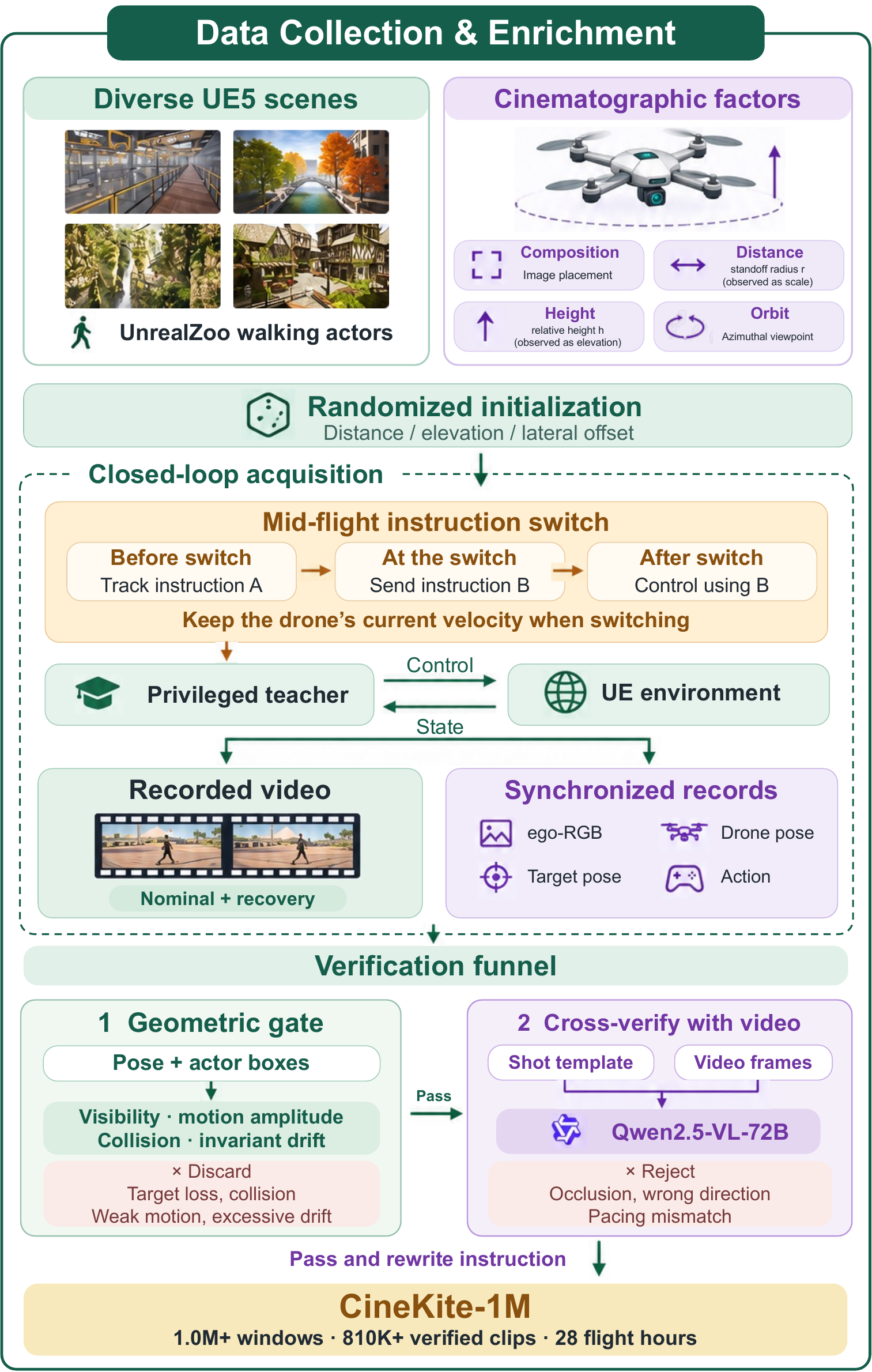}
  \caption{\textbf{Automated data collection and enrichment pipeline.} Across diverse UE5 scenes and four cinematographic factors under randomized initialization, a privileged teacher executes closed-loop rollouts with velocity-preserving instruction switches. Geometric gating and Qwen2.5-VL-72B video verification then curate and rewrite instructions for \textbf{CineKite-1M}.}
  \label{fig:data_engine}
\end{figure}

\paragraph{Cinematographic Factors and Taxonomy.}
Following classical shot grammar~\cite{mascelli1965five,brown2016cinematography}, fixed-intrinsics single-subject transitions span four factors: \textbf{composition}, \textbf{distance}, \textbf{height}, and \textbf{orbit}. Combining these factors yields a principled 35-category space: (i) \textbf{5 framing tasks} (center hold and four-way recomposition) isolating 2D control; (ii) \textbf{18 single-motion--framing pairs} combining dolly, crane, or orbit with centered or rule-of-thirds anchors; and (iii) \textbf{12 dual-motion couplings} pairing distinct motions across all sign combinations to probe cross-axis interference. Unlike fixed-trajectory~\cite{jiang2024ccd,courant2024et,lin2025acdc} or visibility-only~\cite{pueyo2024cinempc} suites, evaluating $\mathcal{A}(\ell_t)$ and $\mathcal{I}(\ell_t)$ on unscripted walkers (static counterparts in Supplementary Material) jointly tests shot progression, invariant locking, and command chaining.

\paragraph{Online Instruction Changes.}
During continuous filming, instructions may switch online at unknown arrival times $\{t_k\}$, where $\ell_t=\ell_k$ holds on $[t_k, t_{k+1})$. At each switch $t_k$, the drone retains its physical state $x_{t_k}$ and resets its stage-onset anchor to $t_0(\ell_t)=t_k$, requiring continuous adaptation from ongoing position and momentum.

\section{Scalable Closed-Loop Data Generation}
\label{sec:data_engine}

Built atop \textbf{UnrealZoo}~\cite{zhong2025unrealzoo}, we construct an automated closed-loop acquisition and verification pipeline (\cref{fig:data_engine}) that aligns language intent, ego-RGB visuals, and physical control under unpredicted subject motion for \textbf{CineKite-1M}.

\paragraph{Closed-Loop Acquisition.}
Across 40+ photo-realistic UE5 scenes with articulated walking actors, a privileged geometric teacher executes all 35 shot categories (\cref{sec:problem}) from randomized distances, elevations, and lateral offsets (\cref{fig:data_engine}, top). To expose off-nominal states absent from single-shot rollouts, the scheduler injects velocity-preserving instruction switches while logging clock-synchronized $1024\times 1024$ ego-RGB, actor/drone poses, relations $s_t$, and actions $(u_t^{\mathrm{body}}, \dot{\theta}_g)$ across nominal and recovery segments (Supplementary Material).

\paragraph{Multi-Stage Verification and Enrichment.}
Rollouts pass through a two-stage filter (\cref{fig:data_engine}, bottom): (1) \textbf{Deterministic Geometric Gating} discards target loss, collisions, weak active-axis motion, or excessive invariant drift; and (2) \textbf{VLM Video Cross-Verification} prompts Qwen2.5-VL-72B~\cite{bai2025qwen25vl} on video keyframes and shot specs to reject occlusions, wrong polarity, or pacing errors, rewriting passed episodes with scene context into naturalistic directing instructions without leaking numeric targets (Supplementary Material). This yields \textbf{CineKite-1M}: $810\mathrm{K}{+}$ verified $3\,\mathrm{s}$ trajectory clips from $1.0\,\mathrm{M}{+}$ causal windows ($28\,\mathrm{h}$ at $10\,\mathrm{Hz}$) over scene-disjoint splits.

\section{Progress-Grounded Relational Control}
\label{sec:method}

HeyCine coordinates language-directed filming across three rate-matched stages (\cref{fig:architecture}): ${\sim}1\,\mathrm{Hz}$ vision-language relation planning (\cref{sec:intent}), ${\sim}10\,\mathrm{Hz}$ invariant-preserving grounding (\cref{sec:interface}), and decoupled airframe-reflex (${\sim}10\,\mathrm{Hz}$) plus optical-gaze (${\sim}30\,\mathrm{Hz}$) control (\cref{sec:reflex}).

\subsection{Vision-Language Relation Planning}
\label{sec:intent}

\paragraph{Coarse-Grained Visual Progress Token.}
A single frame $I_t$ cannot reveal how far a transition has progressed since its stage onset $t_0(\ell_t)$, which resets to $t_k$ at each instruction switch. Our ${\sim}1\,\mathrm{Hz}$ Qwen3-VL backbone therefore encodes the instruction $\ell_t$, the 4-frame history $\mathcal{I}_{\leq t}$ (\cref{sec:problem}), and the onset frame $I_{t_0}$ into tokens $T_t^{\mathrm{vlm}}$. Pooling per-frame spatial tokens into $\bar{f}_{\tau} = \mathrm{Pool}(\mathcal{E}_{\mathrm{vis}}(I_\tau))$, we project current-versus-onset features into a \textbf{Coarse Visual Progress Token}:
\begin{equation}
  p_t^{\mathrm{vis}} = \mathrm{MLP}\Big(\big[\, (\bar{f}_t - \bar{f}_{t_0}) \;\|\; (\bar{f}_t \odot \bar{f}_{t_0}) \,\big]\Big),
  \label{eq:vis_progress}
\end{equation}
which encodes change direction ($\bar{f}_t - \bar{f}_{t_0}$) and onset-frame similarity ($\bar{f}_t \odot \bar{f}_{t_0}$).

\paragraph{Elapsed-Time Masking.}
If elapsed time $t_{\mathrm{cmd}}$ is fed directly, the planner learns to time out near the average shot duration instead of checking whether the target view is reached, stopping early under flight lag. Via \textbf{Scalar-Time Dropout}, we zero the elapsed-time input ($t_{\mathrm{cmd}} \leftarrow 0$) with probability $p_{\mathrm{drop}}$ during training and keep it zero at inference, forcing completion to rely on visual progress $p_t^{\mathrm{vis}}$ and $\hat{z}_{\leq t}$.

\paragraph{Fusing VLM Conditioning with Fast Flow Planning.}
To avoid slow autoregressive decoding at control rates, we generate relational plans via conditional flow matching~\cite{lipman2023flow}. We concatenate the multimodal context $C_t = [T_t^{\mathrm{vlm}} \,\|\, p_t^{\mathrm{vis}} \,\|\, \mathcal{E}_{\mathrm{state}}(\hat{z}_{\leq t})]$. A lightweight Transformer head then predicts relational deltas $\Delta\hat{S}_t = \{\Delta\hat{s}_{t+\delta}\}_{\delta \in \mathcal{T}_p}$ over horizon $T$. Starting from Gaussian noise, $K$-step Euler integration synthesizes coupled 5D deltas in parallel (objective and normalization in Supplementary Material).

\subsection{Invariant-Preserving Horizon Grounding}
\label{sec:interface}

An asynchronous buffer bridges ${\sim}1\,\mathrm{Hz}$ planning to ${\sim}10\,\mathrm{Hz}$ grounding, mapping $\Delta\hat{S}_t$ into reference knots $\mathcal{S}_t^{\mathrm{ref}}$ over control lookahead $T_c$ ($T_c \le T_r \le T$) while enforcing the invariant factors $\mathcal{I}(\ell_t)$.

\paragraph{Online Re-Anchoring and Far-Secant Rate.}
Between ${\sim}1\,\mathrm{Hz}$ updates, we re-anchor buffered plans to live observations $s_t$ via $s_{t+\tau}^{\mathrm{ref}} = s_t + \tau\dot{s}^{\mathrm{ref}}$. For bounded 2D framing $(c_x, c_y)$, we use the full-horizon rate. For 3D channels $(\log a, \beta, \theta)$, we extract the far-secant rate over $[T_s, T]$, skipping the startup window $[0, T_s]$ where platform inertia dominates:
\begin{equation}
  \dot{s}_{\mathrm{2D}}^{\mathrm{ref}} = \tfrac{1}{T}\Delta\hat{s}_{\mathrm{2D},t+T}, \quad
  \dot{s}_{\mathrm{3D}}^{\mathrm{ref}} = \tfrac{\Delta\hat{s}_{\mathrm{3D},t+T} - \Delta\hat{s}_{\mathrm{3D},t+T_s}}{T - T_s}.
  \label{eq:far_secant}
\end{equation}

\paragraph{Geometric Radius and Height Locks.}
Because $(\log a,\theta)$ jointly encode radius and height (\cref{sec:problem}), locking either factor constrains both channels. To prevent cross-axis drift when $r$ or $h$ belongs to $\mathcal{I}(\ell_t)$, we project reference knots onto two geometric constraints before tracking (closed-form projections and mount calibration in Supplementary Material):
(i) \textbf{Radius lock:} during pure orbits ($r,h \in \mathcal{I}(\ell_t)$), tracking lag tends to widen the standoff; we linearly relax target scale $\log a_{t+\tau}^{\mathrm{ref}}$ back toward its onset value $\log a(t_0)$ over relaxation window $T_r$, which fixes the radius once height is locked.
(ii) \textbf{Height lock:} because elevation satisfies $\tan\theta = h/r$ while apparent area scales inversely with squared distance, holding sightline angle $\theta$ constant during a dolly push-in or pull-back forces the camera to dive or climb; we therefore adjust $\theta_{t+\tau}^{\mathrm{ref}}$ in lockstep with predicted scale change $\Delta\log a_{t+\tau}$ to preserve relative height $h$.

\subsection{Corrective Reflex Control}
\label{sec:reflex}

\paragraph{Airframe Reflex and Optical Gaze Servo.}
Gimbal pitch has near-zero inertia, whereas multirotor translation is second-order with aerodynamic drag; coupling the two in a single policy induces pitch and altitude oscillations. We split execution (\cref{fig:architecture}, 3a--3b) into two rate-matched loops driven by $\mathcal{S}_t^{\mathrm{ref}}$: (i) \textbf{Airframe Reflex (${\sim}10\,\mathrm{Hz}$):} a GRU residual policy $\pi_\Phi$ refines a nominal proportional-derivative tracker $\mathcal{B}_{\mathrm{nom}}$ from subject-relative errors $E_t$ (built from lookahead knots over $T_c$, drone yaw, and subject heading $\varphi$) and control history $H_t^{\mathrm{ctrl}}$ ($s_{\le t}$, ego velocity/pitch, $u_{t-1}$):
\begin{equation}
  u_t^{\mathrm{body}} = \mathcal{B}_{\mathrm{nom}}(s_t, \mathcal{S}_t^{\mathrm{ref}}) + \pi_\Phi(H_t^{\mathrm{ctrl}}, E_t);
  \label{eq:reflex_law}
\end{equation}
and (ii) \textbf{Optical Gaze Servo (${\sim}30\,\mathrm{Hz}$):} gimbal pitch rate $\dot{\theta}_g$ directly regulates vertical framing $(c_y - c_y^*)$, decoupled from airframe lag; horizontal framing $c_x$ is regulated by the airframe loop.

\paragraph{Off-Nominal Transition-Recovery Imitation.}
Nominal-only imitation never encounters the compressed standoffs or opposing momentum left by a switch, so the policy stalls in these off-nominal states. Using transition-recovery rollouts $\mathcal{D}_{\mathrm{rec}}$ collected via DAgger~\cite{ross2011dagger} alongside nominal demonstrations $\mathcal{D}_{\mathrm{nom}}$, we train $\pi_\Phi$ to regress normalized teacher velocity residuals $u_t^{\dagger\mathrm{body}} - \mathcal{B}_{\mathrm{nom}}$ across $\mathcal{D}_{\mathrm{nom}} \cup \mathcal{D}_{\mathrm{rec}}$ (loss formulation and hyperparameters $p_{\mathrm{drop}}{=}0.60$, $K{=}5$, $T{=}3.0\,\mathrm{s}$, $T_s{=}T_r{=}2.0\,\mathrm{s}$, $T_c{=}1.0\,\mathrm{s}$ in Supplementary Material).

\section{Experiments}
\label{sec:experiments}

\begin{table*}[t]
\centering\scriptsize
\renewcommand{\arraystretch}{0.78}
\setlength{\tabcolsep}{0pt}
\caption{\textbf{Quantitative evaluation on (a) CineKite-Single ($12\,\mathrm{s}$ single-stage shots across 35 categories) and (b) CineKite-Switch ($24\,\mathrm{s}$ continuous three-stage shots without state resets; open-loop baselines replan at $t_k\in\{0,8,16\}\,\mathrm{s}$).} \textbf{Bold}/\underline{underline}: best/second-best among non-privileged language-directed methods. Gray rows ($^*$) denote privileged controllers requiring exact numeric stage targets $(\Delta r^*,\Delta\beta^*,\Delta h^*)$ and 3D metric depth; in (b), WHAM + PID$^*$ uses smoothed multi-second stage references (unsmoothed step switches are isolated in \cref{tab:interface_reanchor}).}
\begin{tabular*}{\textwidth}{@{\extracolsep{\fill}}lllcccccc@{}}
\toprule
\textbf{Paradigm} & \textbf{Method} & \textbf{Target Spec.} & Ax.\ Dir$\uparrow$ & Completion$\uparrow$ & Preservation$\uparrow$ & Tracking$\uparrow$ & Jerk ($\mathrm{m/s^3}$)$\downarrow$ & Ang.\ Acc ($^\circ/\mathrm{s^2}$)$\downarrow$ \\
\midrule
\multicolumn{9}{@{}l}{\textbf{(a) CineKite-Single}} \\
\midrule
 & CCD & Language & 56.1\% & 8.8 & 47.4 & 41.8 & \underline{1.6} & \underline{11.1} \\
 Open-Loop & GenDoP & Language & 51.8\% & $-2.9$ & 53.2 & 53.2 & \textbf{0.3} & \textbf{6.8} \\
Trajectory Generators & CineGEN & Language & 46.6\% & $-5.8$ & 32.9 & 40.7 & 228.9 & 397.1 \\
 & TKCAM & Language & \underline{57.9\%} & \underline{12.3} & 25.5 & 45.3 & 5.2 & 157.2 \\
\midrule
 & HIEVT & Language & 49.4\% & 10.4 & \underline{56.8} & \underline{57.2} & 22.8 & 50.3 \\
Closed-Loop Controllers & \textcolor{gray}{CineMPC$^*$} & \textcolor{gray}{Numeric Goal$^*$} & \textcolor{gray}{96.9\%} & \textcolor{gray}{94.3} & \textcolor{gray}{86.5} & \textcolor{gray}{81.5} & \textcolor{gray}{55.4} & \textcolor{gray}{134.5} \\
 & \textcolor{gray}{WHAM + PID$^*$} & \textcolor{gray}{Numeric Goal$^*$} & \textcolor{gray}{100.0\%} & \textcolor{gray}{98.8} & \textcolor{gray}{74.0} & \textcolor{gray}{72.3} & \textcolor{gray}{29.4} & \textcolor{gray}{11.4} \\
\midrule
\textbf{Relational Control (Ours)} & \textbf{HeyCine} & \textbf{Language} & \textbf{97.2\%} & \textbf{82.4} & \textbf{66.5} & \textbf{69.2} & 2.7 & 12.8 \\
\specialrule{\lightrulewidth}{\aboverulesep}{1.5pt}\specialrule{\lightrulewidth}{0pt}{\belowrulesep}
\multicolumn{9}{@{}l}{\textbf{(b) CineKite-Switch}} \\
\midrule
 & CCD & Language & 48.3\% & $-5.7$ & 41.0 & 43.1 & 10.0 & \underline{13.8} \\
Open-Loop & GenDoP & Language & 31.5\% & $-10.4$ & 49.6 & 49.8 & \textbf{0.4} & \textbf{11.8} \\
Trajectory Generators & CineGEN & Language & 43.1\% & $-23.3$ & 19.9 & 43.3 & 101.3 & 368.9 \\
 & TKCAM & Language & 40.0\% & $-12.3$ & 23.7 & 15.7 & 26.3 & 294.6 \\
\midrule
 & HIEVT & Language & \underline{50.9\%} & \underline{13.8} & \underline{55.4} & \underline{56.8} & 26.9 & 67.1 \\
Closed-Loop Controllers & \textcolor{gray}{CineMPC$^*$} & \textcolor{gray}{Numeric Goal$^*$} & \textcolor{gray}{70.7\%} & \textcolor{gray}{32.1} & \textcolor{gray}{71.8} & \textcolor{gray}{67.6} & \textcolor{gray}{70.9} & \textcolor{gray}{164.1} \\
 & \textcolor{gray}{WHAM + PID$^*$} & \textcolor{gray}{Numeric Goal$^*$} & \textcolor{gray}{100.0\%} & \textcolor{gray}{98.9} & \textcolor{gray}{91.5} & \textcolor{gray}{81.7} & \textcolor{gray}{0.6} & \textcolor{gray}{4.9} \\
\midrule
\textbf{Relational Control (Ours)} & \textbf{HeyCine} & \textbf{Language} & \textbf{96.5\%} & \textbf{83.7} & \textbf{76.5} & \textbf{73.0} & \underline{4.4} & 18.7 \\
\bottomrule
\end{tabular*}

\label{tab:main_35_benchmark}
\end{table*}

\subsection{Experimental Setup}
\label{sec:exp_setup}

\paragraph{Benchmark Suites and Input Contracts.}
Closed-loop evaluations run in a UE5 multi-rotor testbed across 14 unseen scenes, pairing a $1024\times 1024$ RGB gimbaled camera ($90^\circ$ FOV) with unscripted walking humans. \textbf{CineKite-Single} comprises $120$ single-stage $12\,\mathrm{s}$ episodes across all 35 categories. \textbf{CineKite-Switch} comprises $120$ continuous $24\,\mathrm{s}$ three-stage episodes ($360$ stages, $240$ unreset switches). Privileged controllers ($^*$) require expert-specified numeric stage targets $(\Delta r^*, \Delta\beta^*, \Delta h^*)$ and 3D metric depth. By contrast, HeyCine uses only natural language (e.g., \emph{``push in closer as the pillar glides past, hold height, and orbit counterclockwise while keeping the walker centered''}), RGB, and 2D box plus coarse yaw cues (scene and prompt catalogs in Supplementary Material).

\paragraph{Unified Evaluation Metrics.}
Because unpredicted subject motion precludes a single ground-truth 3D path, we evaluate closed-loop rollouts at $10\,\mathrm{Hz}$ in subject-relative coordinates. Metrics span the four cinematographic factors (\cref{sec:problem}): 2D composition, standoff distance, relative height, and azimuthal orbit angle. Each instruction partitions these factors into \textbf{active axes} $\mathcal{A}$ commanded to transition and \textbf{invariant axes} $\mathcal{I}$ locked to stage onset $t_0$:
\begin{itemize}[leftmargin=1.1em,itemsep=1pt,topsep=1pt,parsep=0pt]
  \item \emph{Intent Direction Consistency}: \textbf{Ax.\ Dir}$\uparrow$ ($\%$) measures the percentage of active axes in $\mathcal{A}$ whose terminal displacement matches the instructed direction without net reversal.
  \item \emph{Composite Intent Execution}: \textbf{Completion}$\uparrow$ ($[-100,100]$) scores terminal directional and amplitude agreement on active axes $\mathcal{A}$ ($100$ for target progression, $0$ for no motion, negative for opposite motion). \textbf{Preservation}$\uparrow$ ($[0,100]$) measures \emph{cross-axis invariant locking} on uncommanded axes $\mathcal{I}$ relative to $t_0$ ($100$ for zero parasitic drift). \textbf{Tracking}$\uparrow$ ($[0,100]$) evaluates continuous in-frame retention and relational adherence across the shot ($0$ if the subject leaves the frame).
  \item \emph{Control Smoothness}: \textbf{Jerk}$\downarrow$ ($\mathrm{m/s^3}$) and \textbf{Ang.\ Acc}$\downarrow$ ($^\circ/\mathrm{s^2}$) report RMS 3D translational jerk and rotational acceleration over the rollout.
\end{itemize}
Exact normalization kernels, per-axis tolerances, and evaluation windows are detailed in the Supplementary Material.

\paragraph{Baselines.}
We benchmark HeyCine against both open-loop trajectory generators and closed-loop controllers. (1) \textbf{Open-Loop Generators} include CCD~\cite{jiang2024ccd}, GenDoP~\cite{zhang2025gendop}, CineGEN~\cite{zhou2026cinegen}, and TKCAM~\cite{yang2026tkcam}, adapted to closed-loop execution from initial observations (Supplementary Material). (2) \textbf{Closed-Loop Controllers} include end-to-end VLM-based active tracking method (HIEVT~\cite{wu2026hievt}), numeric-goal MPC method (CineMPC$^*$~\cite{pueyo2024cinempc}), and numeric-goal PID method using monocular 3D human pose estimates (WHAM~\cite{shin2024wham} + PID$^*$).

\begin{figure*}[t]
  \centering
  \includegraphics[width=\textwidth]{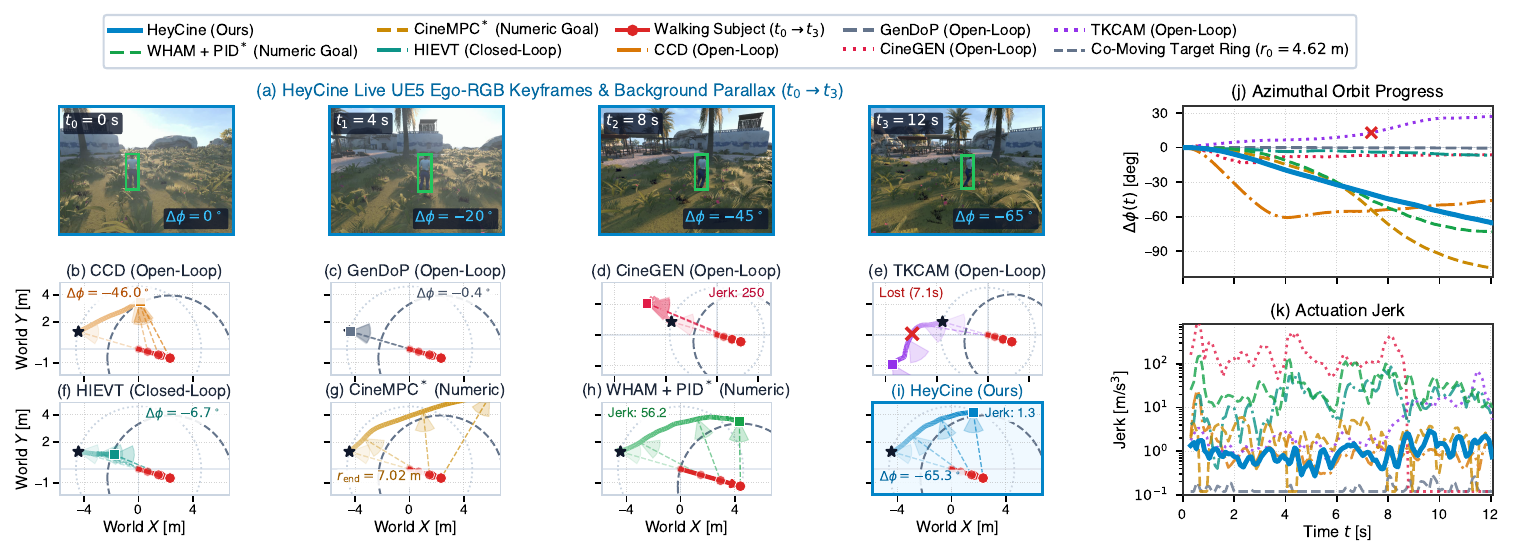}
  \vspace{-0.7cm}
  \caption{\textbf{Single-episode qualitative comparison around an unscripted moving subject across all eight methods.} Counterclockwise orbit at fixed standoff ($r_0{=}4.62\,\mathrm{m}$) and height around a moving walker ($t_0\to t_3$): \textbf{(a)} HeyCine live UE5 ego-RGB keyframes ($0\text{--}12\,\mathrm{s}$) showing centered framing and background parallax; \textbf{(b)--(i)} top-down world paths $(X,Y)$ with sightlines, frustums, and target ring show CCD stalling ($\Delta\phi{=}-46.0^\circ$), GenDoP freezing ($\Delta\phi{=}-0.4^\circ$), CineGEN jumping ($250\,\mathrm{m/s^3}$), TKCAM losing the walker ($7.1\,\mathrm{s}$), HIEVT stalling ($\Delta\phi{=}-6.7^\circ$), CineMPC$^*$ spiraling ($r_{\mathrm{end}}{=}7.02\,\mathrm{m}$), and WHAM + PID$^*$ swinging wide in this episode, whereas \textbf{HeyCine} sweeps a locked arc ($\Delta\phi{=}-65.3^\circ$); \textbf{(j)--(k)} HeyCine matches privileged progress at $42\times$ lower jerk ($1.3$ vs.\ $56.2\,\mathrm{m/s^3}$).}
  \vspace{-0.3cm}
  \label{fig:orbit_3d}
\end{figure*}

\subsection{Main Results on CineKite-Single}
\label{sec:exp_main}

Across \cref{tab:main_35_benchmark}(a), HeyCine leads every non-privileged language method by $+39.3\,\mathrm{pp}$ in Ax.\ Dir and $6.7\times$ in Completion at low jerk ($2.7\,\mathrm{m/s^3}$), revealing three structural bottlenecks alongside \cref{fig:orbit_3d}.

\paragraph{Limited Motion and Trajectory Drift.}
Smoothness alone misleads: all four open-loop generators collapse near chance directionality ($46.6\text{--}57.9\%$) and near-zero Completion. Although GenDoP attains the lowest jerk ($0.3\,\mathrm{m/s^3}$) and moderate Preservation ($53.2$), synthesizing paths in static world coordinates fails under unpredicted motion (\cref{fig:orbit_3d}(b--e,j)). It induces either \emph{insufficient camera motion} (GenDoP hovering, CCD cutting the chord early) or \emph{severe trajectory drift} (CineGEN jumping at $228.9\,\mathrm{m/s^3}$ and TKCAM losing the walker).

\paragraph{Dimensionality Bottleneck of 2D Servoing.}
Image-plane servoing keeps the subject visible in HIEVT, yet stalls on 3D shot progression. HIEVT reaches second place among language methods on Preservation and Tracking, but stays at chance directionality ($49.4\%$, $10.4$ Completion) with $8.4\times$ higher jerk than HeyCine. Geometrically, 2D centering $(c_x, c_y)$ is ambiguous in 3D: stationary panning and 3D orbiting yield identical 2D errors despite distinct parallax (\cref{fig:orbit_3d}(f)). Reactive 2D servoing thus chases gait oscillations instead of advancing 3D transitions.

\paragraph{Comparison with Privileged Numeric Controllers.}
Privileged controllers gain higher single-stage Completion ($94.3$ in CineMPC$^*$, $98.8$ in WHAM + PID$^*$ vs.\ $82.4$) from \emph{input privilege}---oracle targets $(\Delta r^*, \Delta\phi^*, \Delta h^*)$ unavailable in plain language---yet language-only HeyCine already surpasses CineMPC$^*$ on Ax.\ Dir ($97.2\%$ vs.\ $96.9\%$) while leading all language baselines on Preservation ($66.5$ vs.\ $56.8$). Crucially, enforcing tight 3D metric objectives over noisy monocular WHAM poses injects severe actuation chatter: CineMPC$^*$ incurs $20.5\times$ higher jerk ($55.4\,\mathrm{m/s^3}$) and $10.5\times$ higher angular acceleration ($134.5^\circ/\mathrm{s^2}$), and WHAM + PID$^*$ incurs $10.9\times$ higher jerk ($29.4\,\mathrm{m/s^3}$), whereas HeyCine's 2D-scale/bearing interface stays smooth at $2.7\,\mathrm{m/s^3}$. Even replacing oracle targets in WHAM + PID$^*$ with Qwen predicted scalars $(\hat{\Delta r}, \hat{\Delta\beta}, \hat{\Delta h})$ incurs scale ambiguity ($0.44\,\mathrm{m}$ radial, $14.3^\circ$ orbit error), trailing HeyCine on Tracking ($63.4$ vs.\ $69.2$) at $10.0\times$ higher jerk ($27.1\,\mathrm{m/s^3}$).

\begin{table*}[t]
\centering\scriptsize
\caption{\textbf{Ablations on CineKite-Single (a--c) and re-anchoring on CineKite-Switch (d).} \textbf{Bold}/\underline{underline}: best/2nd per suite.}
\renewcommand{\arraystretch}{0.72}
\setlength{\tabcolsep}{0pt}
\begin{tabular*}{\textwidth}{@{\extracolsep{\fill}}lcccccc@{}}
\toprule
\textbf{Ablated Variant} & Ax.\ Dir$\uparrow$ & Completion$\uparrow$ & Preservation$\uparrow$ & Tracking$\uparrow$ & Jerk ($\mathrm{m/s^3}$)$\downarrow$ & Ang.\ Acc ($^\circ/\mathrm{s^2}$)$\downarrow$ \\
\midrule
\multicolumn{7}{@{}l}{\textbf{(a) Vision-Language Relation Planner (\cref{sec:intent})}} \\
\quad w/o Coarse Visual Progress Token & 66.7\% & 41.6 & \underline{63.7} & 59.8 & \textbf{2.1} & \textbf{8.4} \\
\quad w/o Scalar-Time Dropout ($p_{\mathrm{drop}}{=}0$) & 66.7\% & 28.9 & 62.0 & \underline{61.3} & 3.4 & 19.3 \\
\midrule
\multicolumn{7}{@{}l}{\textbf{(b) Invariant-Preserving Horizon Grounding (\cref{sec:interface})}} \\
\quad w/o Far-Secant Rate Extraction & 72.7\% & \underline{52.2} & 59.1 & 54.6 & 2.8 & \underline{11.0} \\
\quad w/o Radius and Height Locks & \underline{75.0\%} & 42.0 & 21.0 & 56.4 & \underline{2.3} & 16.5 \\
\midrule
\multicolumn{7}{@{}l}{\textbf{(c) Corrective Reflex Control (\cref{sec:reflex})}} \\
\quad w/o GRU Reflex (Planner + Classical PID) & 57.1\% & 30.4 & 34.8 & 56.4 & 17.6 & 28.3 \\
\quad w/o Transition-Recovery Data ($\mathcal{D}_{\mathrm{nom}}$ Only) & \underline{75.0\%} & 28.9 & 54.6 & 60.4 & 2.7 & 14.5 \\
\midrule
\textbf{HeyCine (Full Model, Single)} & \textbf{97.2\%} & \textbf{82.4} & \textbf{66.5} & \textbf{69.2} & 2.7 & 12.8 \\
\specialrule{\lightrulewidth}{\aboverulesep}{1.5pt}\specialrule{\lightrulewidth}{0pt}{\belowrulesep}
\multicolumn{7}{@{}l}{\textbf{(d) Stage-Onset Re-Anchoring on CineKite-Switch (\cref{sec:exp_switch})}} \\
\quad w/o Re-Anchoring (No onset reset) & 58.9\% & 17.4 & 67.6 & 66.6 & \textbf{1.8} & -- \\
\quad \textbf{HeyCine (Full Model, Switch, $t_0\leftarrow t_k$)} & \textbf{96.5\%} & \textbf{83.7} & \textbf{76.5} & \textbf{73.0} & 4.4 & 18.7 \\
\bottomrule
\end{tabular*}

\label{tab:ablation_single}
\end{table*}

\vspace{-0.1cm}
\subsection{Results on CineKite-Switch}
\vspace{-0.1cm}
\label{sec:exp_switch}

Evaluating continuous $24\,\mathrm{s}$ three-stage directing without state resets (\cref{tab:main_35_benchmark}(b)) reverses the ranking between HeyCine and numeric-goal MPC (CineMPC$^*$).

\paragraph{Replanning at Instruction Switches.}
All four open-loop generators show lower direction consistency
and Completion on CineKite-Switch than on CineKite-Single. Even when re-triggered at $t_k\in\{0,8,16\}\,\mathrm{s}$, trajectory generators assume near-hover initial states: confronting residual velocity alongside a moving walker amplifies jerk by $5\text{--}6\times$ (CCD: $1.6\to 10.0$; TKCAM: $5.2\to 26.3\,\mathrm{m/s^3}$), drives Completion negative across all four open-loop methods ($-5.7$ to $-23.3$), and collapses TKCAM Tracking from $45.3$ to $15.7$.

\paragraph{Control Responses to Instruction Switches.}
Under online switches, language-only \textbf{HeyCine} outperforms privileged CineMPC$^*$ across all six metrics: CineMPC$^*$ loses two-thirds of its Completion ($94.3\to 32.1$), whereas HeyCine achieves $+25.8\,\mathrm{pp}$ higher Ax.\ Dir ($96.5\%$ vs.\ $70.7\%$), $+51.6$ higher Completion ($83.7$), $+4.7$ higher Preservation ($76.5$ vs.\ $71.8$), $+5.4$ higher Tracking ($73.0$ vs.\ $67.6$), $16.1\times$ lower jerk ($4.4$ vs.\ $70.9\,\mathrm{m/s^3}$), and $8.8\times$ lower angular acceleration ($18.7$ vs.\ $164.1^\circ/\mathrm{s^2}$).

\paragraph{The Smoothed PID Upper Bound.}
WHAM + PID$^*$ leads all six metrics in \cref{tab:main_35_benchmark}(b), but as an upper bound: beyond oracle targets and metric depth, it receives externally smoothed stage references that remove the switch transient before control. Withdrawing only this smoothing on identical dynamics, the same controller shows $32.0\%$ post-switch out-of-frame and $77.1^\circ/\mathrm{s^2}$ peak angular acceleration under oracle step switches, versus $0.0\%$ and $41.4^\circ/\mathrm{s^2}$ for HeyCine (\cref{tab:interface_reanchor}). A fully specified, pre-smoothed tracker is strong by construction; plain language supplies neither the numeric specifications (Qwen-predicted scalars incur $0.44\,\mathrm{m}$ radial and $14.3^\circ$ orbit error; Supplementary Material) nor the smoothing, as real intent changes arrive as steps.

\vspace{-0.1cm}
\subsection{Ablation Study}
\vspace{-0.1cm}
\label{sec:exp_ablation}

\cref{tab:ablation_single} ablates one component at a time on CineKite-Single (a--c) and stage-onset re-anchoring on CineKite-Switch (d).

\paragraph{Visual Progress vs.\ Elapsed Time.}
HeyCine judges shot completion visually rather than from elapsed time (\cref{tab:ablation_single}(a)). Removing $p_t^{\mathrm{vis}}$ (\emph{w/o Coarse Visual Progress Token}) leaves raw Qwen3-VL tokens $T_t^{\mathrm{vlm}}$ ($\ell_t, \mathcal{I}_{\leq t}, I_{t_0}$) and $\hat{z}_{\leq t}$: lacking an onset-to-current visual delta, the planner underestimates the remaining 3D travel
and predicts smaller movements
($2.1\,\mathrm{m/s^3}$ jerk, $41.6$ Completion). Feeding unmasked elapsed time $t_{\mathrm{cmd}}$ (\emph{w/o Scalar-Time Dropout}, $p_{\mathrm{drop}}{=}0$) drops Completion further to $28.9$: the planner learns to decelerate after a fixed duration despite lag, while framing errors excite yaw oscillation ($19.3^\circ/\mathrm{s^2}$).

\paragraph{Horizon Grounding and Invariant Locks.}
Far-secant extraction and geometric locks enable tracking and invariant control (\cref{tab:ablation_single}(b)). Replacing the $[T_s, T]$ 3D slope (\cref{eq:far_secant}) with $[0, T_c]$ rates (\emph{w/o Far-Secant Rate Extraction}) repeats startup drag lag, dropping Tracking to $54.6$ (worst overall). Removing $\mathcal{I}(\ell_t)$ projection (\emph{w/o Radius and Height Locks}) keeps active axes smooth ($2.3\,\mathrm{m/s^3}$, $75.0\%$ Ax.\ Dir), yet widens orbits and makes dollies dive or climb, collapsing Preservation $3.2\times$ ($66.5\to 21.0$).

\begin{table}[t]
\centering\scriptsize
\renewcommand{\arraystretch}{0.74}
\setlength{\tabcolsep}{0pt}
\vspace{-0.3cm}
\caption{\textbf{Coupling stratification on CineKite-Single ($5 / 18 / 12$ categories).} \textbf{Bold}/\underline{underline}: best/2nd among language methods.}
\vspace{-0.1cm}
\begin{tabular*}{\columnwidth}{@{\extracolsep{\fill}}lcccccc@{}}
\toprule
 & \multicolumn{2}{c}{\textbf{Framing (2D)}} & \multicolumn{2}{c}{\textbf{Single-Motion}} & \multicolumn{2}{c@{}}{\textbf{Dual-Coupled}} \\
\cmidrule(lr){2-3}\cmidrule(lr){4-5}\cmidrule(l){6-7}
\textbf{Method} & Pres.$\uparrow$ & Track.$\uparrow$ & Pres.$\uparrow$ & Track.$\uparrow$ & Pres.$\uparrow$ & Track.$\uparrow$ \\
\midrule
GenDoP & 55.6 & 69.6 & 51.3 & 55.3 & \underline{55.1} & 43.1 \\
CineGEN & 51.8 & 63.9 & 33.2 & 41.8 & 24.5 & 29.3 \\
HIEVT & \underline{61.4} & \underline{76.3} & \underline{57.3} & \underline{58.0} & 54.1 & \underline{48.1} \\
\midrule
\textbf{HeyCine (Ours)} & \textbf{69.0} & \textbf{82.0} & \textbf{62.7} & \textbf{70.3} & \textbf{71.5} & \textbf{62.4} \\
\bottomrule
\end{tabular*}

\label{tab:coupling_tiers}
\end{table}

\begin{table}[t]
\centering\scriptsize
\caption{\textbf{Same-drone target-switching stress test.} Post-switch OOF ($\%$) and peak ang.\ accel.\ ($^\circ/\mathrm{s^2}$).}
\renewcommand{\arraystretch}{0.74}
\setlength{\tabcolsep}{0pt}
\begin{tabular*}{\columnwidth}{@{\extracolsep{\fill}}lccc@{}}
\toprule
\textbf{Controller} & Ax.\ Dir$\uparrow$ & Out-of-Frame$\downarrow$ & Peak Ang.\ Acc ($^\circ/\mathrm{s^2}$)$\downarrow$ \\
\midrule
WHAM + PID$^*$ & \textbf{100.0\%} & 32.0\% & 77.1 \\
\textbf{HeyCine (Ours)} & \textbf{100.0\%} & \textbf{0.0\%} & \textbf{41.4} \\
\bottomrule
\end{tabular*}

\label{tab:interface_reanchor}
\end{table}

\paragraph{Residual Reflex and Off-Nominal Recovery.}
GRU reflex control and recovery imitation prevent oscillations and stalls (\cref{tab:ablation_single}(c)). Setting $\pi_\Phi \equiv 0$ in \cref{eq:reflex_law} (\emph{w/o GRU Reflex}) runs memoryless PID $\mathcal{B}_{\mathrm{nom}}$ without history $H_t^{\mathrm{ctrl}}$, causing back-and-forth oscillations under drag lag that collapse preservation ($34.8$), reduce Completion to ($30.4$), and spike jerk $6.5\times$ ($17.6\,\mathrm{m/s^3}$). Training $\pi_\Phi$ solely on $\mathcal{D}_{\mathrm{nom}}$
(\emph{w/o Transition-Recovery Data}) yields
$28.9$ Completion and $54.6$ Preservation,
with $2.7\,\mathrm{m/s^3}$ jerk.

\paragraph{Necessity of Stage-Onset Re-Anchoring.}
Resetting stage onset ($t_0\leftarrow t_k$) at switches prevents visual-progress saturation (\cref{tab:ablation_single}(d)). Without onset reset, $t_0$ remains fixed at the start
of the first instruction throughout the episode.
This variant obtains $17.4$ Completion and
$67.6$ Preservation, with $1.8\,\mathrm{m/s^3}$ jerk.
Resetting $t_0 \leftarrow t_k$ improves Completion
to $83.7$ ($4.8\times$) and Preservation to $76.5$.

\vspace{-0.1cm}
\subsection{Diagnostic Analysis}
\vspace{-0.1cm}
\label{sec:exp_diagnostic}

\paragraph{Sensitivity to Coupling Complexity.}
Stratifying CineKite-Single by active 3D axes---2D Framing ($0$), Single-Motion ($1$), and Dual-Coupled ($2$)---against representative language baselines (GenDoP, CineGEN, HIEVT) shows HeyCine scaling cleanly (\cref{tab:coupling_tiers}). It achieves the highest scores in all six comparisons, holding Preservation strong ($69.0/62.7\to 71.5$, $+16.4\,\mathrm{pt}$ over GenDoP) and leading Dual-Coupled Tracking ($62.4$ vs.\ $48.1$), while CineGEN collapses ($51.8\to 24.5$ Pres., $63.9\to 29.3$ Track.) and HIEVT/GenDoP drop $28.2$/$26.5\,\mathrm{pt}$ in Tracking.

\paragraph{Same-Drone Command Switching.}
\cref{tab:interface_reanchor} isolates the step-switch protocol behind \cref{sec:exp_switch}: identical drone dynamics, oracle targets switching as steps, and no external smoothing.

\vspace{-0.2cm}
\section{Conclusion}
\vspace{-0.2cm}
\label{sec:conclusion}

We presented \textbf{HeyCine}, a progress-grounded relational control framework for language-directed embodied cinematography. Factorizing filming into camera--subject relations decouples progression from disturbance rejection, with grounding and decoupled reflex loops executing language plans across unreset switches. On \textbf{CineKite}, HeyCine leads language baselines in direction consistency and execution at low jerk, and outperforms numeric-goal MPC under mid-shot switches.

HeyCine still struggles with highly dynamic subjects whose motion outpaces ${\sim}1\,\mathrm{Hz}$ relational replanning, and its single-subject state does not yet support multi-subject framing; both remain future work.

\section*{LLM Usage Statement}
OpenAI ChatGPT models were used to polish the language
and improve the clarity and consistency of the manuscript.
The authors take full responsibility for the content.
\clearpage
{
    \small
    \bibliographystyle{ieeenat_fullname}
    \bibliography{references}
}
\clearpage
\maketitlesupplementary
\setcounter{section}{0}
\setcounter{table}{0}
\setcounter{figure}{0}
\setcounter{equation}{0}
\renewcommand{\thesection}{S\arabic{section}}
\renewcommand{\thetable}{S\arabic{table}}
\renewcommand{\thefigure}{S\arabic{figure}}
\renewcommand{\theequation}{S\arabic{equation}}
\section{Method Mathematical Details and Hyperparameters}
\label{sec:supp_method}

\subsection{Sightline Bearing Anchoring (Main Paper Sec.~3)}
\label{sec:supp_bearing}

In Eq.~(1) of the main paper, the 5D visual relation state is $s_t = [c_x(t), c_y(t), \log a(t), \beta(t), \theta(t)]^\top$. To decouple horizontal 2D framing $c_x(t)$ from 3D azimuthal orbit sweep $\Delta\beta(t)$, we anchor the horizontal camera--subject bearing $\beta(t)$ to the stage-onset optical sightline. Specifically, given horizontal camera field-of-view $\alpha$ ($\alpha = 90^\circ$ in our testbed) and normalized horizontal box center $c_x(t) \in [0, 1]$, the horizontal image-ray offset from the optical axis is:
\begin{equation}
  \gamma_t = \arctan\!\big((2c_x(t) - 1)\tan(\alpha / 2)\big).
  \label{eq:supp_imageray}
\end{equation}
Combined with camera yaw $\psi(t)$ and stage-onset reference $\psi_{\mathrm{ref}}(t_0) = \psi(t_0) + \gamma_{t_0}$, the onset-anchored bearing is $\beta(t) = \mathrm{wrap}\big(\psi(t) + \gamma_t - \psi_{\mathrm{ref}}(t_0)\big)$, where $\mathrm{wrap}(\cdot)$ maps angles to $(-\pi, \pi]$. Consequently, panning the camera to reframe $c_x$ without translating around the subject leaves $\psi(t) + \gamma_t$ invariant ($\Delta\beta \approx 0$), whereas orbiting around the subject changes $\beta(t)$ even when the subject remains centered ($c_x \approx 0.5$).

\subsection{Conditional Flow Matching Objective (Main Paper Sec.~5.1)}
\label{sec:supp_cfm}

Given a planning horizon $\mathcal{T}_p = \{0.5, 1.0, 1.5, 2.0, 2.5, 3.0\}\,\mathrm{s}$ ($T = 3.0\,\mathrm{s}$), the ground-truth relational delta trajectory is $Y_t = \{\Delta s_{t+\delta}\}_{\delta \in \mathcal{T}_p} \in \R^{|\mathcal{T}_p| \times 5}$, where $\Delta\beta$ is wrapped to $(-\pi,\pi]$. Targets are standardized channel-wise using training-split statistics $(\mu_Y, \Sigma_Y)$: $\tilde{Y}_t = \Sigma_Y^{-1}(Y_t - \mu_Y)$. During training, we sample Gaussian noise $\epsilon \sim \mathcal{N}(0, I)$ and flow time $\lambda \sim \mathcal{U}[0, 1]$, forming the linear interpolation path $X_\lambda = (1 - \lambda)\epsilon + \lambda\tilde{Y}_t$. The Transformer flow head $v_\Theta(X_\lambda, \lambda, C_t)$ predicts the velocity field conditioned on the multimodal context $C_t = [T_t^{\mathrm{vlm}} \,\|\, p_t^{\mathrm{vis}} \,\|\, \mathcal{E}_{\mathrm{state}}(\hat{z}_{\leq t})]$ via:
\begin{equation}
  \mathcal{L}_{\mathrm{intent}}(\Theta) = \mathbb{E}_{\tilde{Y}_t, \epsilon, \lambda}\!\Big[\big\| W^{1/2}\!\big(v_\Theta(X_\lambda, \lambda, C_t) - (\tilde{Y}_t - \epsilon)\big) \big\|_2^2\Big],
  \label{eq:supp_cfm}
\end{equation}
where $W = \mathrm{diag}(w_{c_x}, w_{c_y}, w_{\log a}, w_\beta, w_\theta)$ weights the five visual channels. At inference, starting from $X_0 \sim \mathcal{N}(0, I)$, we integrate $v_\Theta$ with $K=5$ uniform Euler steps ($\Delta\lambda = 0.2$) and unstandardize $\Delta\hat{S}_t = \Sigma_Y X_1 + \mu_Y$.

\subsection{Closed-Form Geometric Radius and Height Locks (Main Paper Sec.~5.2)}
\label{sec:supp_locks}

Between ${\sim}1\,\mathrm{Hz}$ planner updates, buffered plans are re-anchored to live observations $s_t$ at ${\sim}10\,\mathrm{Hz}$ over control lookahead $\tau \in [0, T_c]$ ($T_c = 1.0\,\mathrm{s}$). When distance or height belongs to the invariant set $\mathcal{I}(\ell_t)$, we apply two closed-form geometric projections before passing reference knots $\mathcal{S}_t^{\mathrm{ref}}$ to the reflex controller:
\begin{itemize}[leftmargin=1.2em,itemsep=2pt]
  \item \textbf{Radius lock ($\log a \in \mathcal{I}(\ell_t)$):} To counter centrifugal standoff widening during pure orbits or lateral framing, target log-area is linearly relaxed from the current observation $\log a_t$ toward the stage-onset value $\log a(t_0)$ over relaxation window $T_r = 2.0\,\mathrm{s}$:
  \begin{equation}
    \log a_{t+\tau}^{\mathrm{ref}} = \log a_t + \frac{\tau}{T_r}\big(\log a(t_0) - \log a_t\big).
    \label{eq:supp_rlock}
  \end{equation}
  \item \textbf{Height lock ($\Delta z \in \mathcal{I}(\ell_t)$):} Let $\theta_{\mathrm{bias}}$ denote the calibrated camera--gimbal elevation mount offset and $\theta_0 = \theta(t_0)$. Because physical height offset satisfies $\Delta z = r \tan(\theta - \theta_{\mathrm{bias}})$ while apparent box area scales as $a \propto (r^2 + \Delta z^2)^{-1} \approx r^{-2}$ for shallow elevations, preserving $\Delta z$ under predicted scale change $\Delta\log a_{t+\tau} = \log a_{t+\tau}^{\mathrm{ref}} - \log a(t_0)$ requires adjusting elevation in lockstep:
  \begin{equation}
    \theta_{t+\tau}^{\mathrm{ref}} = \arctan\!\Big(\tan(\theta_0 - \theta_{\mathrm{bias}})\exp\!\big(\tfrac{1}{2}\Delta\log a_{t+\tau}\big)\Big) + \theta_{\mathrm{bias}}.
    \label{eq:supp_hlock}
  \end{equation}
\end{itemize}

\subsection{Residual Reflex Objective and Hyperparameters (Main Paper Sec.~5.3)}
\label{sec:supp_reflex}

The ${\sim}10\,\mathrm{Hz}$ GRU residual policy $\pi_\Phi(H_t^{\mathrm{ctrl}}, E_t)$ refines the nominal proportional-derivative tracker $\mathcal{B}_{\mathrm{nom}}(s_t, \mathcal{S}_t^{\mathrm{ref}})$. Over the combined nominal and DAgger transition-recovery dataset $\mathcal{D} = \mathcal{D}_{\mathrm{nom}} \cup \mathcal{D}_{\mathrm{rec}}$, $\pi_\Phi$ is trained to regress teacher velocity residuals $\Delta u_t^\dagger = u_t^{\dagger\mathrm{body}} - \mathcal{B}_{\mathrm{nom}}(s_t, \mathcal{S}_t^{\mathrm{ref}})$ normalized by per-axis authority scale $S_u$:
\begin{equation}
  \mathcal{L}_{\mathrm{reflex}}(\Phi) = \mathbb{E}_{\mathcal{D}}\Big[\big\| S_u^{-1}\big(\pi_\Phi(H_t^{\mathrm{ctrl}}, E_t) - \Delta u_t^\dagger\big) \big\|_2^2\Big].
  \label{eq:supp_reflex}
\end{equation}
\cref{tab:supp_hyperparams} summarizes all architectural and control hyperparameters used across our experiments.

\begin{table}[t]
\centering\scriptsize
\renewcommand{\arraystretch}{0.88}
\setlength{\tabcolsep}{1pt}
\begin{tabular*}{\columnwidth}{@{\extracolsep{\fill}}llc@{}}
\toprule
\textbf{Component} & \textbf{Parameter} & \textbf{Value} \\
\midrule
\multirow{4}{*}{Perception \& Input} & RGB resolution / Horiz. FOV $\alpha$ & $1024\times 1024$ / $90^\circ$ \\
& History frames / step & $4$ frames / $0.5\,\mathrm{s}$ \\
& Planning rate / Grounding rate & ${\sim}1\,\mathrm{Hz}$ / ${\sim}10\,\mathrm{Hz}$ \\
& Optical gaze pitch servo rate & ${\sim}30\,\mathrm{Hz}$ \\
\midrule
\multirow{4}{*}{Flow Planner (Sec.~5.1)} & VLM backbone & Qwen3-VL \\
& Prediction horizon $T$ / steps $|\mathcal{T}_p|$ & $3.0\,\mathrm{s}$ / $6$ ($0.5\,\mathrm{s}$ step) \\
& Euler integration steps $K$ & $5$ \\
& Scalar-time dropout $p_{\mathrm{drop}}$ & $0.60$ (train), $1.0$ (infer) \\
\midrule
\multirow{3}{*}{Grounding (Sec.~5.2)} & Far-secant startup skip $T_s$ & $2.0\,\mathrm{s}$ (3D over $[2,3]\,\mathrm{s}$) \\
& Radius lock relaxation window $T_r$ & $2.0\,\mathrm{s}$ \\
& Control lookahead horizon $T_c$ & $1.0\,\mathrm{s}$ \\
\bottomrule
\end{tabular*}
\caption{\textbf{System and control hyperparameters.} All values are fixed across CineKite-Single and CineKite-Switch.}
\label{tab:supp_hyperparams}
\end{table}

\section{Dataset, Benchmark Taxonomy, Metrics, and Baselines}
\label{sec:supp_data}

\subsection{CineKite-1M Acquisition and Verification (Main Paper Sec.~4)}
\label{sec:supp_dataset}

\paragraph{Closed-Loop Acquisition and Recovery Segments.}
Built atop UnrealZoo~\cite{zhong2025unrealzoo}, our automated data engine executes all 35 shot categories across $40+$ UE5 scenes with articulated walking actors. Episodes initialize with randomized horizontal standoff ($3.0\text{--}8.0\,\mathrm{m}$), relative height ($0.5\text{--}3.0\,\mathrm{m}$), and lateral offset. To expose off-nominal velocity and standoff states, the scheduler injects velocity-preserving instruction switches at random intermediate timestamps while logging clock-synchronized $1024\times 1024$ ego-RGB frames, drone/actor 6-DoF poses, relational states $s_t$, and privileged teacher commands $(u_t^{\dagger\mathrm{body}}, \dot{\theta}_g^\dagger)$ at $10\,\mathrm{Hz}$.

\begin{figure*}[t]
  \centering
  \includegraphics[width=\textwidth]{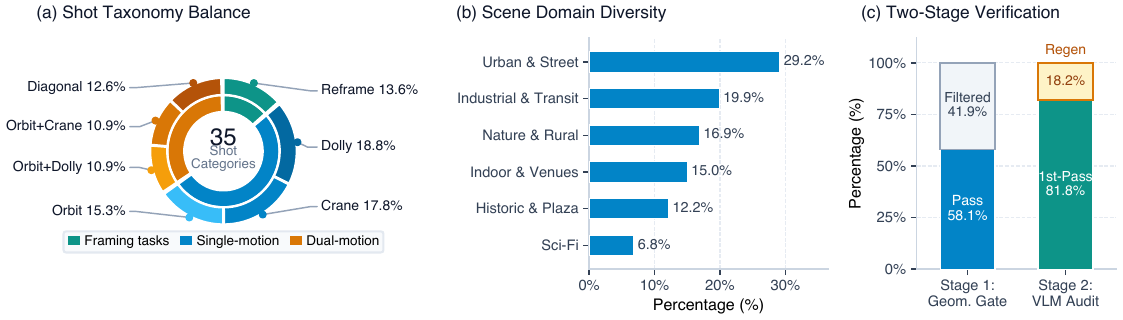}
  \caption{\textbf{CineKite-1M corpus breakdown and multi-stage verification funnel.} Distribution across the 35 cinematographic categories, scene diversity, and retention rates across deterministic geometric gating and VLM video cross-verification.}
  \label{fig:supp_dataset_stats}
\end{figure*}

\paragraph{Two-Stage Verification and Enrichment.}
Raw rollouts pass through:
(1) \textbf{Deterministic Geometric Gating}, which discards episodes with target loss, environment collision, insufficient active-axis displacement, or excessive invariant drift; and
(2) \textbf{VLM Video Cross-Verification}, which prompts Qwen2.5-VL-72B~\cite{bai2025qwen25vl} on sampled video keyframes alongside the shot specification to reject occlusions, reversed motion polarity, or severe pacing errors. Passed episodes are rewritten with observed scene landmarks into naturalistic directing prompts without leaking numeric targets. Overall statistics of the curated corpus are summarized in \cref{fig:supp_dataset_stats}.

\subsection{35-Category Taxonomy, Scene Catalog, and Prompts (Main Paper Sec.~3 \& Sec.~6.1)}
\label{sec:supp_taxonomy}

Following classical shot grammar~\cite{mascelli1965five,brown2016cinematography}, our 35-category taxonomy spans four cinematographic factors: \textbf{composition} (center, left/right rule-of-thirds, upper/lower framing), \textbf{distance} (dolly in/out), \textbf{height} (crane up/down), and \textbf{orbit} (clockwise/counterclockwise). \cref{tab:supp_taxonomy} lists the three structural tiers (5 framing, 18 single-motion, and 12 dual-coupled categories).

\begin{table}[t]
\centering\scriptsize
\renewcommand{\arraystretch}{0.88}
\begin{tabular*}{\columnwidth}{@{\extracolsep{\fill}}lcp{5.0cm}@{}}
\toprule
\textbf{Tier} & \textbf{Count} & \textbf{Factor Combinations} \\
\midrule
Framing (2D) & 5 & Center hold; reframe to left/right third or upper/lower frame (3D distance, height, orbit held invariant). \\
Single-Motion & 18 & $\{ \text{Dolly In/Out}, \text{Crane Up/Down}, \text{Orbit CW/CCW} \} \allowbreak{}\times \{ \text{Center}, \text{Left-Third}, \text{Right-Third} \}$ ($6\times 3 = 18$). \\
Dual-Coupled & 12 & Pairwise couplings of $\{\text{Dolly}\times\text{Crane}\}$, $\{\text{Dolly}\times\text{Orbit}\}$, and $\{\text{Crane}\times\text{Orbit}\}$ across all $4$ sign combinations ($3\times 4 = 12$). \\
\bottomrule
\end{tabular*}
\caption{\textbf{35-category cinematographic taxonomy in CineKite.} Each category partitions the four factors into active axes $\mathcal{A}(\ell_t)$ and invariant axes $\mathcal{I}(\ell_t)$.}
\label{tab:supp_taxonomy}
\end{table}

\paragraph{Scene and Prompt Catalog.}
Evaluations cover diverse indoor and outdoor UE5 environments (\eg, \texttt{AsianTemple}, \texttt{Brass\_Streets}, \texttt{ContainerYard\_Night}, \texttt{DowntownWest}, \texttt{EF\_Lewis\_2}, \texttt{Greek\_Island}, \texttt{ModularGothic\_Day/Night}, \texttt{ModularSciFiSeason1}, \texttt{Supermarket}, \texttt{Tokyo}, \texttt{Western\_Garden}). \cref{tab:supp_prompts} shows representative structured specifications alongside their VLM-enriched naturalistic directing instructions.

\begin{table}[t]
\centering\scriptsize
\renewcommand{\arraystretch}{0.88}
\begin{tabular*}{\columnwidth}{@{\extracolsep{\fill}}lp{5.8cm}@{}}
\toprule
\textbf{Scene / Shot} & \textbf{Structured Spec vs.\ Video-Enriched Instruction} \\
\midrule
\texttt{Greek\_Island} & \textbf{Spec:} Follow subject at initial horizontal standoff and height; orbit CCW; keep centered. \\
\emph{(Orbit CCW)} & \textbf{Enriched:} \emph{``Follow the walker at the initial horizontal standoff over the flower-dotted grassy slope, hold relative height alongside the white buildings, and orbit counterclockwise to reveal the pavilion while keeping the subject centered.''} \\
\midrule
\texttt{Brass\_Streets} & \textbf{Spec:} Push in closer; hold initial relative height; orbit CCW; keep centered. \\
\emph{(Dolly+Orbit)} & \textbf{Enriched:} \emph{``Push in closer to shorten horizontal standoff as the carved pillar glides past on the left, hold initial relative height as the archway recedes, and orbit counterclockwise to bring the distant red banners into view.''} \\
\midrule
\texttt{AsianTemple} & \textbf{Spec:} Hold standoff; lower relative height; hold bearing; keep centered. \\
\emph{(Crane Down)} & \textbf{Enriched:} \emph{``Follow at initial horizontal standoff over the sunlit grass, lower elevation to bring the ground texture closer, and keep the distant rock line fixed in the background while keeping the walker centered.''} \\
\bottomrule
\end{tabular*}
\caption{\textbf{Representative structured vs.\ video-enriched instructions.} Enriched prompts incorporate scene landmarks without leaking numeric setpoints.}
\label{tab:supp_prompts}
\end{table}

\subsection{Exact Evaluation Metric Kernels and Tolerances (Main Paper Sec.~6.1)}
\label{sec:supp_metrics}

Rollouts are resampled onto a $10\,\mathrm{Hz}$ causal grid over $[t_0, T]$ across the four factors $\mathcal{F} = \{\mathrm{comp}, \mathrm{dist}, \mathrm{height}, \mathrm{orbit}\}$: normalized 2D box center $u(t) \in [0, 1]^2$, log standoff ratio $\ln(r(t)/r(t_0))$, height offset $\Delta z(t)$, and azimuthal sweep $\Delta\phi(t)$. An axis $k \in \mathcal{F}$ is classified as active ($k \in \mathcal{A}$) if its commanded goal $g_k$ exceeds its deadband ($0.05$ normalized units for composition, $0.05$ distance ratio, $0.05\,\mathrm{m}$ height, $2.0^\circ$ orbit), and invariant ($j \in \mathcal{I}$) otherwise. Let $W_{\mathrm{hold}} = [T - 2\,\mathrm{s}, T]$ denote the terminal hold window, $\bar{m}_k$ the mean realized displacement on $W_{\mathrm{hold}}$, $\bar{e}_j \ge 0$ the mean invariant drift from $t_0$ on $W_{\mathrm{hold}}$, $e_k(t) \ge 0$ the instantaneous error, and $\mathbb{I}_{\mathrm{vis}}(t) \in \{0, 1\}$ the subject visibility indicator:
\begin{align}
  \mathrm{Ax.\ Dir} &= \frac{100}{|\mathcal{A}|}\sum_{k\in\mathcal{A}} \mathbb{I}\!\left(\frac{\langle \bar{m}_k, g_k \rangle}{\|g_k\|_2^2} > 0\right), \\
  \mathrm{Completion} &= \frac{1}{|\mathcal{A}|}\sum_{k\in\mathcal{A}} \frac{200\,\langle \bar{m}_k, g_k \rangle}{\|\bar{m}_k\|_2^2 + \|g_k\|_2^2} \in [-100, 100], \\
  \mathrm{Preservation} &= \frac{1}{|\mathcal{I}|}\sum_{j\in\mathcal{I}} \frac{100\,\tau_j^2}{\tau_j^2 + \bar{e}_j^2} \in [0, 100], \\
  \mathrm{Tracking} &= \frac{1}{|\mathcal{F}|}\sum_{k\in\mathcal{F}} \frac{1}{|W_k|}\int_{W_k} \mathbb{I}_{\mathrm{vis}}(t)\frac{100\,\tau_k}{\tau_k + e_k(t)}\,\mathrm{d}t,
\end{align}
where $W_k = [t_0, T]$ for $k \in \mathcal{I}$ and $W_k = W_{\mathrm{hold}}$ for $k \in \mathcal{A}$. The frozen per-axis tolerance scales are $\tau_{\mathrm{comp}} = \sqrt{0.08^2 + 0.12^2} \approx 0.144$, $\tau_{\mathrm{dist}} = 0.12$ (relative ratio), $\tau_{\mathrm{height}} = 0.15\,\mathrm{m}$, $\tau_{\mathrm{bearing}} = 8.0^\circ$ (when held invariant), and $\tau_{\mathrm{orbit}} = 5.0^\circ$ (when active). Smoothness metrics report RMS 3D translational jerk ($\mathrm{m/s^3}$) and RMS $SO(3)$ angular acceleration ($^\circ/\mathrm{s^2}$) over $[t_0, T]$.

\subsection{Baseline Closed-Loop Adaptation (Main Paper Sec.~6.1)}
\label{sec:supp_baselines}

Open-loop trajectory generators (\textbf{CCD}~\cite{jiang2024ccd}, \textbf{GenDoP}~\cite{zhang2025gendop}, \textbf{CineGEN}~\cite{zhou2026cinegen}, \textbf{TKCAM}~\cite{yang2026tkcam}) predict camera trajectories in a canonical frame from initial observations. To evaluate them in closed-loop UE5 flight, each generator is anchored to the drone and subject pose at stage onset $t_0$ (re-triggered at $t_k \in \{0, 8, 16\}\,\mathrm{s}$ in CineKite-Switch) and tracked via the same multi-rotor velocity controller. \textbf{HIEVT}~\cite{wu2026hievt} runs online at each control step from RGB and instruction text. Privileged controllers (\textbf{CineMPC$^*$}~\cite{pueyo2024cinempc} and \textbf{WHAM + PID$^*$}) receive exact numeric stage goals $(\Delta r^*, \Delta\phi^*, \Delta h^*)$ and online monocular 3D human pose estimates from WHAM~\cite{shin2024wham}.

\section{VLM-Goal Analysis and Diagnostic Studies}
\label{sec:supp_exp}

\subsection{VLM-Predicted Scalar Goals for PID (Main Paper Sec.~6.2--6.3)}
\label{sec:supp_vlm_pid}

In Sec.~6.2 and Sec.~6.3 of the main paper, we noted that replacing oracle numeric targets $(\Delta r^*, \Delta\beta^*, \Delta h^*)$ in \textbf{WHAM + PID$^*$} with scalar goals predicted by Qwen $(\Delta\hat{r}, \Delta\hat{\beta}, \Delta\hat{h})$ still suffers from metric-scale ambiguity and actuation chatter. On the 36-episode pilot diagnostic subset spanning all shot tiers, Qwen-predicted scalar goals incur $0.44\,\mathrm{m}$ mean radial error, $14.3^\circ$ azimuthal orbit error, and $0.47\,\mathrm{m}$ height error relative to the ground-truth stage targets. When fed into WHAM + PID, this yields $63.4$ Tracking (trailing HeyCine's $69.2$ on the full suite) at $27.1\,\mathrm{m/s^3}$ RMS jerk ($10.0\times$ higher than HeyCine's $2.7\,\mathrm{m/s^3}$), because tightening 3D metric setpoints over noisy monocular WHAM depth estimates amplifies high-frequency translation chatter.

\subsection{Controlled Comparison on Identical Physical Drone Dynamics}
\label{sec:supp_same_drone}

To isolate the independent contribution of our \emph{progress-grounded VLM flow planner} from geometric locking, reference smoothing, and recovery control, we extend the same-drone physical protocol of Main Paper Tab.~4 in \cref{tab:supp_same_drone}. All variants operate on identical multi-rotor and gimbal dynamics without free-camera teleportation.

\begin{table}[t]
\centering\scriptsize
\renewcommand{\arraystretch}{0.88}
\setlength{\tabcolsep}{3pt}
\begin{tabular*}{\columnwidth}{@{\extracolsep{\fill}}lcccccc@{}}
\toprule
\textbf{Variant (Same Drone)} & Ax.\ Dir$\uparrow$ & Comp.$\uparrow$ & Pres.$\uparrow$ & Track.$\uparrow$ & Jerk$\downarrow$ & OOF(\%)$\downarrow$ \\
\midrule
\shortstack[l]{Parser + WHAM\\+ Ruckig + PID} & 90.3\% & \textbf{65.5} & \textbf{86.8} & \textbf{67.8} & \textbf{1.46} & 3.7\% \\
\shortstack[l]{Parser + Locks\\+ Reflex (No VLM)} & 77.4\% & 45.1 & 67.0 & 65.3 & 2.61 & \textbf{0.0\%} \\
\textbf{HeyCine (Full)} & \textbf{91.9\%} & 63.7 & 70.8 & \textbf{67.8} & 2.70 & \textbf{0.0\%} \\
\bottomrule
\end{tabular*}
\caption{\textbf{Controlled comparison on identical physical drone dynamics (36-episode subset, 12 scenes / 25 categories; $n{=}31\text{--}34$ paired observable cases).} Removing the VLM flow planner (\emph{No VLM}) drops Ax.\ Dir by $14.5\,\mathrm{pp}$ and Completion by $18.6\,\mathrm{pt}$. Meanwhile, the Ruckig-smoothed WHAM+PID baseline still incurs $3.7\%$ OOF.}
\label{tab:supp_same_drone}
\end{table}

\subsection{Subject Walking-Speed Sensitivity and Static Counterparts}
\label{sec:supp_speed}

As discussed in Main Paper Sec.~3 (static counterparts) and Sec.~7 (highly dynamic subjects), subject locomotion speed directly governs the demand for closed-loop relational adaptation. \cref{tab:supp_speed} evaluates representative methods across four speed regimes---from static subjects ($0.0\,\mathrm{m/s}$) through slow/normal walking ($1.0\text{--}1.5\,\mathrm{m/s}$) to brisk jogging ($3.0\,\mathrm{m/s}$)---quantifying the operating envelope of ${\sim}1\,\mathrm{Hz}$ relational replanning paired with ${\sim}10\,\mathrm{Hz}$ reflex control.

\begin{table}[t]
\centering\scriptsize
\renewcommand{\arraystretch}{0.88}
\setlength{\tabcolsep}{3pt}
\begin{tabular*}{\columnwidth}{@{\extracolsep{\fill}}lccccc@{}}
\toprule
\textbf{Subject Speed / Method} & Ax.\ Dir$\uparrow$ & Comp.$\uparrow$ & Pres.$\uparrow$ & Track.$\uparrow$ & Jerk$\downarrow$ \\
\midrule
\multicolumn{6}{@{}l}{\textbf{Static Subject ($0.0\,\mathrm{m/s}$, Main Paper Sec.~3 counterpart)}} \\
\quad GenDoP (Open-Loop)$^\dagger$ & 59.7\% & 7.3 & 96.1 & 69.0 & 0.20 \\
\quad CineGEN (Open-Loop)$^\dagger$ & 31.9\% & 5.5 & 50.8 & 43.3 & 373.1 \\
\quad HIEVT (2D Closed-Loop)$^\dagger$ & 40.6\% & 7.3 & 58.1 & 55.6 & 21.0 \\
\quad \textcolor{gray}{CineMPC$^*$ (Numeric+WHAM)}$^\dagger$ & \textcolor{gray}{100.0\%} & \textcolor{gray}{99.6} & \textcolor{gray}{89.6} & \textcolor{gray}{81.5} & \textcolor{gray}{35.4} \\
\quad \textbf{HeyCine (Ours, $36/36$)} & \textbf{81.9\%} & \textbf{56.1} & 59.9 & 65.5 & 1.93 \\
\midrule
\multicolumn{6}{@{}l}{\textbf{Walking Speed Sweep -- Baselines ($0.5\times / 2.0\times$ source speed)$^\ddagger$}} \\
\quad GenDoP ($0.5\times$, $36/36$) & 45.3\% & $-9.3$ & 66.5 & 58.5 & 0.71 \\
\quad GenDoP ($2.0\times$, $36/36$) & 37.3\% & $-16.5$ & 53.8 & 46.9 & 0.71 \\
\quad HIEVT ($0.5\times$, $36/36$) & 49.3\% & 15.1 & 58.6 & 55.9 & 22.4 \\
\quad HIEVT ($2.0\times$, $36/36$) & 53.3\% & 20.8 & 48.6 & 53.6 & 19.6 \\
\midrule
\multicolumn{6}{@{}l}{\textbf{Walking Speed Sweep ($0.5\text{--}2.0\,\mathrm{m/s}$) -- HeyCine}} \\
\quad HeyCine ($0.5\,\mathrm{m/s}$, $36/36$) & 88.9\% & 60.3 & 62.4 & 62.7 & 3.41 \\
\quad HeyCine ($1.0\,\mathrm{m/s}$, $30/36$) & 77.4\% & 50.1 & 47.8 & 53.4 & 6.29 \\
\quad HeyCine ($2.0\,\mathrm{m/s}$, $25/36$) & 76.6\% & 39.6 & 46.5 & 48.1 & 6.55 \\
\bottomrule
\end{tabular*}
\caption{\textbf{Static-subject counterparts and walking-speed sensitivity (36-episode subset).} Evaluates open-loop vs.\ closed-loop behavior on static subjects ($0\,\mathrm{m/s}$) and speed scaling up to $2.0\times$ / $2.0\,\mathrm{m/s}$ ($0.0\%$ OOF across all completed HeyCine runs). $^\dagger$Static baseline runs executed with $\mathrm{seed}=42$ under the frozen protocol. $^\ddagger$Full-denominator runs ($n{=}36$) assigning zero task credit to visually confirmed target-loss episodes.}
\label{tab:supp_speed}
\end{table}

\subsection{Runtime Latency and Memory Profile}
\label{sec:supp_robustness}

\cref{tab:supp_latency} summarizes live closed-loop runtime latency and memory footprint across all four system stages.

\begin{table}[t]
\centering\scriptsize
\renewcommand{\arraystretch}{0.88}
\setlength{\tabcolsep}{2pt}
\begin{tabular*}{\columnwidth}{@{\extracolsep{\fill}}lcccc@{}}
\toprule
\textbf{Module} & \textbf{Rate} & \textbf{Mean (ms)} & \textbf{P95 (ms)} & \textbf{VRAM (GB)} \\
\midrule
Qwen3-VL + Flow Planner (L40S) & ${\sim}1\,\mathrm{Hz}$ & 185.3 & 196.1 & 4.41 \\
Invariant Grounding & ${\sim}10\,\mathrm{Hz}$ & 0.230 & 0.434 & 0 (CPU) \\
GRU Airframe Reflex & ${\sim}10\,\mathrm{Hz}$ & 1.771 & 3.243 & 0 (CPU) \\
Optical Gaze Servo & ${\sim}30\,\mathrm{Hz}$ & 0.027 & 0.062 & 0 (CPU) \\
\bottomrule
\end{tabular*}
\caption{\textbf{Per-stage live closed-loop runtime latency and memory profile.} Measured over $100$ consecutive production control steps (planner on a dedicated NVIDIA L40S; grounding, reflex, and gaze servo on host CPU).}
\label{tab:supp_latency}
\end{table}

\subsection{Closed-Loop Evaluation under Measured Inference Latency}
\label{sec:supp_latency_eval}

Main-paper evaluations step all methods at a common simulated control rate via UnrealZoo time dilation, isolating algorithmic quality from compute. Deployed systems, however, act only after inference completes. We therefore re-evaluate representative methods with \emph{latency injection in simulated time}: an action computed from the observation at time $t$ takes effect at $t + L$, where $L$ is sampled from the per-method latency profile measured on a single fixed GPU (\cref{tab:supp_latency}); the previous command is held during inference, so the effective control rate becomes $\min(f_{\mathrm{nominal}}, 1/L)$. Because HeyCine's ${\sim}1\,\mathrm{Hz}$ planner runs asynchronously from its ${\sim}10\,\mathrm{Hz}$ reflex and ${\sim}30\,\mathrm{Hz}$ gaze loops, planner latency delays plan updates but not feedback correction. We also test a synchronous variant in which the reflex waits for each planner output.

\begin{table}[t]
\centering\scriptsize
\renewcommand{\arraystretch}{0.88}
\setlength{\tabcolsep}{2.5pt}
\begin{tabular*}{\columnwidth}{@{\extracolsep{\fill}}lccccccc@{}}
\toprule
\textbf{Method} & $L$ (ms) & $f_{\mathrm{eff}}$ (Hz) & Ax.\ Dir$\uparrow$ & Comp.$\uparrow$ & Track.$\uparrow$ & Jerk$\downarrow$ & OOF$\downarrow$ \\
\midrule
GenDoP (onset)$^\ddagger$ & 1105 & onset & 38.7\% & $-15.6$ & 49.4 & \textbf{0.72} & 0.8\% \\
HIEVT$^\ddagger$ & 0.94$^*$ & ${\sim}10$ & 48.0\% & 19.6 & 55.3 & 18.8 & 0.9\% \\
\textcolor{gray}{CineMPC$^*$}$^\ddagger$ & \textcolor{gray}{328} & \textcolor{gray}{${\sim}3.0$} & \textcolor{gray}{88.0\%} & \textcolor{gray}{78.2} & \textcolor{gray}{65.2} & \textcolor{gray}{199.8} & \textcolor{gray}{0.0\%} \\
\textcolor{gray}{WHAM + PID$^*$} & \textcolor{gray}{239} & \textcolor{gray}{3.1} & \textcolor{gray}{100.0\%} & \textcolor{gray}{99.2} & \textcolor{gray}{82.9} & \textcolor{gray}{1.57} & \textcolor{gray}{0.0\%} \\
HeyCine (Sync) & 185 & 0.96 & 77.6\% & 43.1 & 54.4 & 4.55 & \textbf{0.0\%} \\
\textbf{HeyCine (Async)} & 185 & 9.69 & \textbf{90.3\%} & \textbf{62.3} & \textbf{66.2} & 2.80 & \textbf{0.0\%} \\
\bottomrule
\end{tabular*}
\caption{\textbf{Closed-loop performance under measured inference latency (36-episode subset).} $L$: median per-call latency of the rate-limiting module ($^*$HIEVT also incurs $9.58\,\mathrm{s}$ Qwen initialization); $f_{\mathrm{eff}}$: effective control-update rate. Decoupling the ${\sim}1\,\mathrm{Hz}$ planner from the ${\sim}10\,\mathrm{Hz}$ reflex (\emph{Async} vs.\ \emph{Sync}) yields $+12.7\,\mathrm{pp}$ Ax.\ Dir, $+19.2\,\mathrm{pt}$ Completion, and $+11.8\,\mathrm{pt}$ Tracking while cutting jerk by $38\%$. $^\ddagger$Full-denominator runs ($n{=}36$) with zero task credit on confirmed target loss.}
\label{tab:supp_latency_eval}
\end{table}

\subsection{Mechanistic Visualizations, Per-Category Breakdown, and Failure Cases}
\label{sec:supp_visuals}

\begin{figure*}[t]
  \centering
  \includegraphics[width=\textwidth]{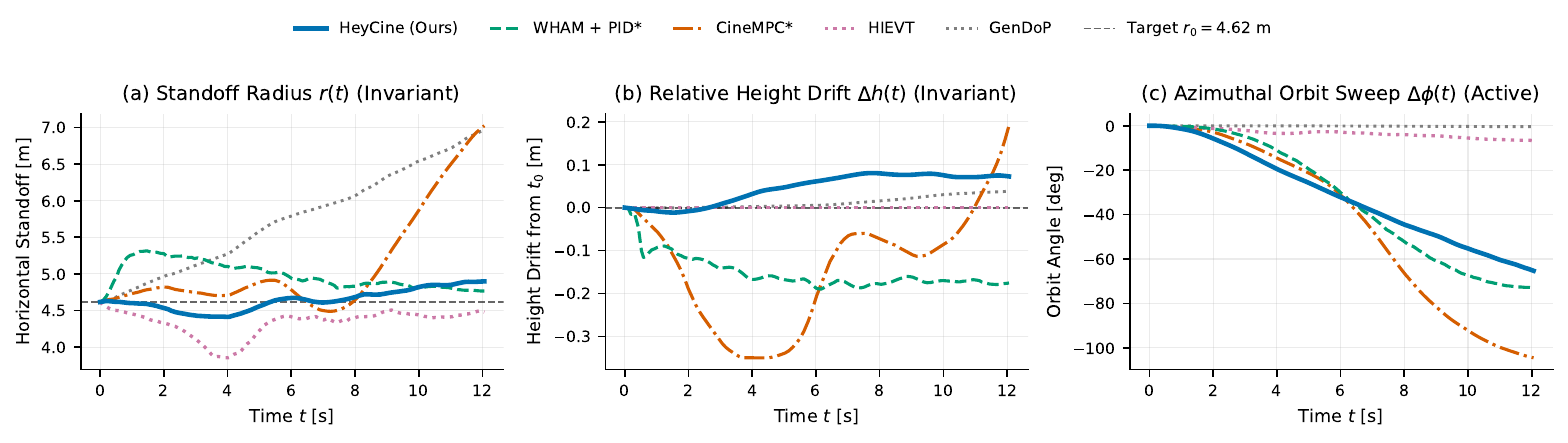}
  \caption{\textbf{Physical invariant preservation during the Fig.~4 orbit episode.} (a) Horizontal standoff radius $r(t)$: \textbf{HeyCine} locks closely around the $4.62\,\mathrm{m}$ onset radius, whereas CineMPC$^*$ spirals outward to $7.02\,\mathrm{m}$ and GenDoP drifts monotonically. (b) Relative height offset $\Delta h(t)$: HeyCine stays within ${\pm}0.08\,\mathrm{m}$ of its initial height. WHAM + PID$^*$ ends about $0.18\,\mathrm{m}$ below its initial height. CineMPC$^*$ drops by about $0.35\,\mathrm{m}$ before ending about $0.2\,\mathrm{m}$ above its initial height. (c) Azimuthal orbit sweep $\Delta\phi(t)$: HeyCine advances a smooth $-65.3^\circ$ arc while HIEVT and GenDoP stall.}
  \label{fig:supp_mechanisms}
\end{figure*}

\begin{figure}[t]
  \centering
  \includegraphics[width=\columnwidth]{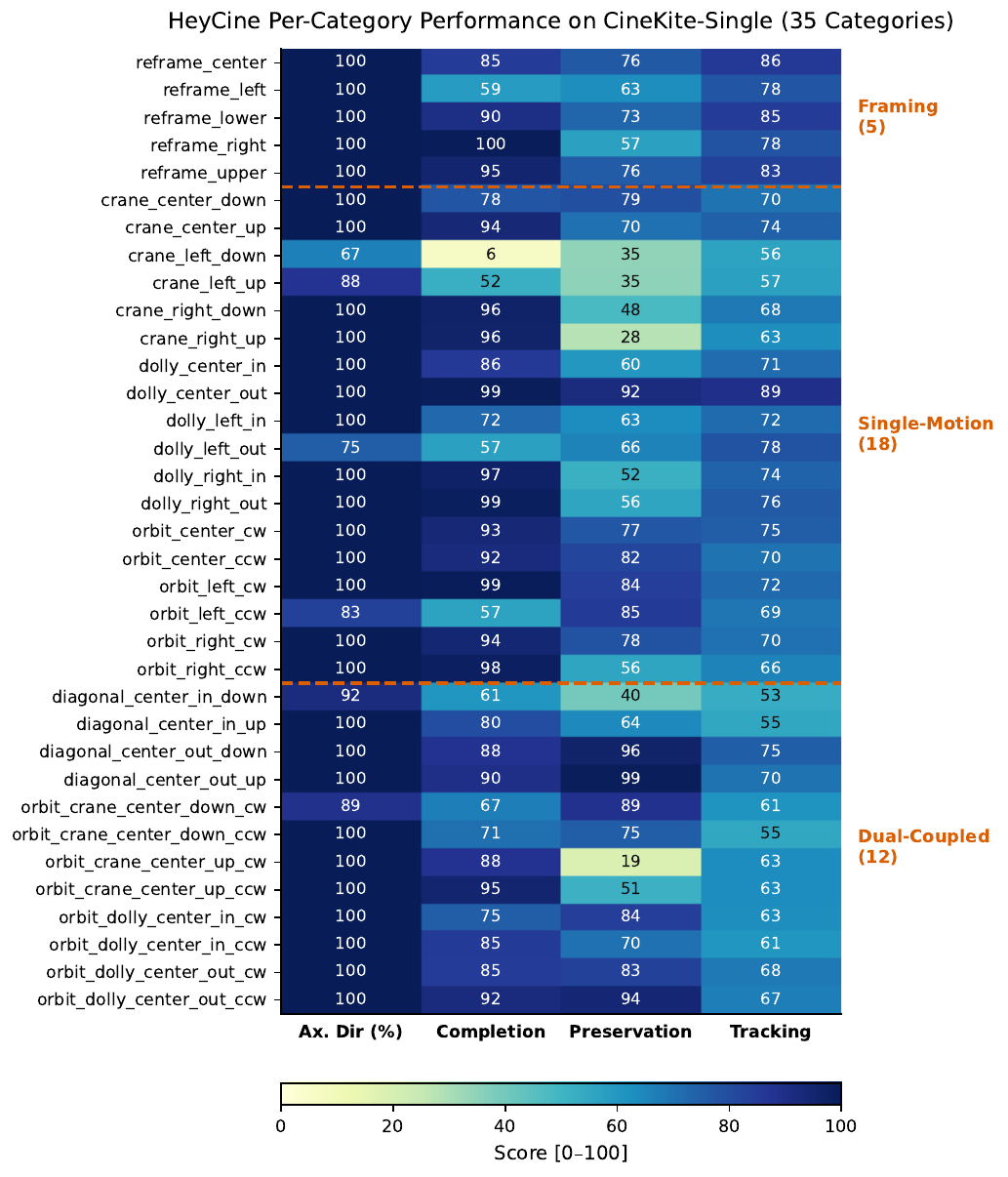}
  \caption{\textbf{Per-category performance of HeyCine across all 35 shot categories on CineKite-Single ($120$ episodes).} Categories are grouped into Framing ($5$), Single-Motion ($18$), and Dual-Coupled ($12$). Cell labels show signed Completion scores; the color scale starts at zero.}
  \label{fig:supp_gallery}
\end{figure}

\paragraph{Failure-Mode Analysis.}
\cref{fig:supp_mechanisms} illustrates how HeyCine preserves standoff radius and relative height during active azimuthal orbiting, while \cref{fig:supp_gallery} breaks down performance across all $35$ categories. Remaining failure modes concentrate in three regimes: (i) \emph{left-third recomposition couplings} (\eg, \texttt{crane\_left\_down} and \texttt{orbit\_left\_ccw}), where lateral framing polarity occasionally conflicts with yaw-based centering; (ii) \emph{high-speed locomotion} (${\ge}1.0\text{--}2.0\,\mathrm{m/s}$ in \cref{tab:supp_speed}), where rapid subject motion outpaces ${\sim}1\,\mathrm{Hz}$ planning or triggers brief detection dropouts; and (iii) \emph{synchronous planning bottlenecks} (\cref{tab:supp_latency_eval}), where blocking the reflex loop on VLM inference causes $3/36$ boundary/tracking failures that disappear under asynchronous execution ($36/36$ pass).

\end{document}